\documentclass[10pt,twocolumn]{article}
\usepackage[letterpaper,textwidth=6.75in,textheight=9.25in,columnsep=0.25in,
            centering]{geometry}
\usepackage[utf8]{inputenc}
\usepackage[T1]{fontenc}
\usepackage{lmodern}
\usepackage{microtype}
\usepackage[raggedright]{titlesec}
\usepackage{enumitem}
\setlist[enumerate]{leftmargin=*}
\usepackage{xcolor}
\usepackage{tabularx}
\usepackage{graphicx}
\usepackage{amsfonts}
\usepackage{amsthm}
\usepackage{amsmath}
\usepackage{etoc}
\usepackage{booktabs,makecell}
\usepackage{algorithm}
\usepackage{algpseudocode}
\usepackage{xurl}
\usepackage[numbers,sort&compress]{natbib}
\usepackage[hidelinks]{hyperref}
\hypersetup{
  pdftitle={Temperature-Conditional GFlowNets via Convex Doob Potentials},
  pdfauthor={Junyu Fan, Tiago da Silva, Salem Lahlou}}

\newtheorem{lemma}{Lemma}
\newtheorem{proposition}{Proposition}
\newtheorem{definition}{Definition}
\newtheorem{corollary}{Corollary}
\newtheorem{example}{Example}

\newcommand{\eqbreak}{\\&}
\newcommand{\eqsep}{\\&}

\usepackage{authblk}

\title{\Large\bfseries Temperature-Conditional GFlowNets via Convex Doob Potentials}
\author[1]{Junyu Fan\thanks{Corresponding author:
  \texttt{junyu.fan@mbzuai.ac.ae}}}
\author[1,2]{Tiago da Silva}
\author[1]{Salem Lahlou}
\affil[1]{Mohamed bin Zayed University of Artificial Intelligence}
\affil[2]{Getulio Vargas Foundation}
\date{}

\begin{document}
\etocdepthtag.toc{mtmain}
\maketitle

\begin{abstract}
Generative Flow Networks (GFlowNets) are generative models that sample combinatorial objects with probability proportional to their reward. Tempering the reward, that is, raising it to a power controlled by a temperature parameter, induces a family of target distributions, and a temperature-conditioned GFlowNet aims to amortize sampling from all of them within a single model. Existing approaches either feed the temperature directly into the policy network, which can cause numerical scaling problems, or only rescale the action scores, which limits expressiveness. Both tend to extrapolate poorly beyond the range of temperatures seen during training. We show that a temperature-conditioned GFlowNet can be derived as a Doob $h$-transform of a temperature-independent measure over future reward. Building on this insight, we propose the Doob GFlowNet. Experiments show that it improves the model's response to temperature within the training range and improves it substantially outside that range. To the best of our knowledge, we also present the first application of
GFlowNets to classical error-correcting code generation, where GFlowNets generate
codes that outperform a profile-matched PEG construction and are more
diverse than those found by PPO and a genetic algorithm. Code is available at {\def\UrlBreaks{\do\/}\def\UrlBigBreaks{}\url{https://github.com/FJY08/doob-gflownets}}.
\end{abstract}

\section{Introduction}

Generative Flow Networks (GFlowNets)~\citep{bengio2021flow, bengio2023foundations}
learn to sample combinatorial objects with probability proportional to their
reward, which lets them balance the quality and diversity of what they
generate. They have been applied in many domains~\citep{jain2022biological,
jain2023multiobjective, zhang2023flows, deleu2022bayesian, deleu2023joint, dasilva2026expert}
and studied extensively in theory~\citep{whitammer2023variational,
whitammer2022trajectory, lahlou2023continuous, brunswic2024nonacyclic,
tiapkin2024entropy, silva2025generalization, silva2025right}.

Different tasks call for different trade-offs. Sometimes we want the
probability mass to concentrate on high-reward regions, and sometimes we are
willing to give up some reward for more diverse samples. GFlowNets control
this trade-off by \emph{tempering} the reward, $p(x\mid\beta)\propto
R(x)^\beta$, where $\beta$ is the inverse temperature. A temperature-conditioned
GFlowNet~\citep{bengio2023foundations} amortizes sampling across temperatures in
a single model, instead of training a separate GFlowNet for each one.

\begin{figure*}[t]
  \centering
  \includegraphics[width=0.92\textwidth]{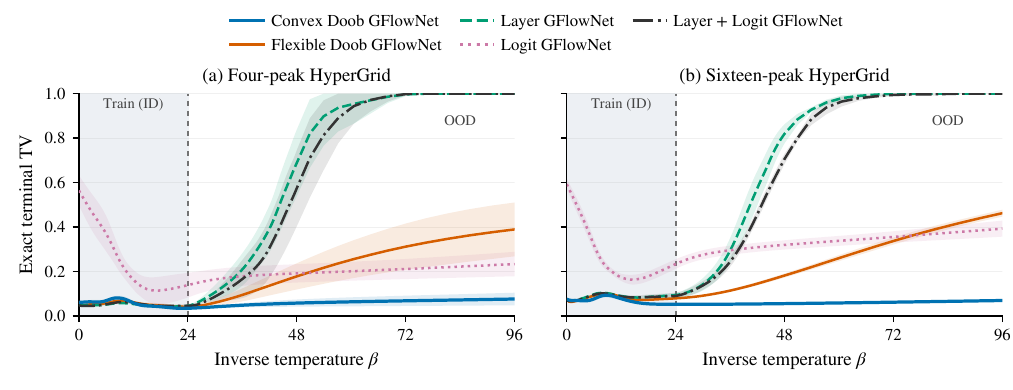}
  \caption{%
  \textbf{The Convex Doob GFlowNet improves goodness-of-fit at extrapolated
  temperatures.} Exact terminal TV on the four-peak and sixteen-peak 4D
  HyperGrid for models trained on $\beta\in[0,24]$ (shaded) and evaluated
  within and beyond the training range. Lines average four maps per family,
  each over five seeds; bands show $\pm1$ standard deviation across map
  means, clipped to $[0,1]$.
}
  \label{fig:main-temperature-result}
\end{figure*}

Existing methods introduce temperature in one of two ways: by feeding a
temperature embedding into the policy network, or by learning a
temperature-dependent scaling of the action logits~\citep{kim2024logits}.
As our experiments show, the first becomes hard to train when the temperature
range is wide, and the second limits how expressive the temperature response
can be. Neither makes use of the structure of the temperature transformation
itself, which could guide learning inside the training range as well as
extrapolation beyond it.

A GFlowNet builds each object step by step, and every step narrows down which
final objects remain reachable. When the temperature changes, the rewards of
these final objects are reweighted, so the policy must change how it weighs
its options at every step. Our approach to this problem is inspired by
statistical mechanics, where changing the temperature leaves a system's
density of states unchanged and only reweights its energy levels
(Appendix~\ref{app:stat-mech}). Following this analogy, we make the following
contributions.

\begin{enumerate}
  \item \textbf{Temperature geometry and Doob GFlowNets.} We show that, with a
backward policy shared across temperatures, every state flow is the Laplace
transform of a fixed measure over future rewards, so that tempering acts on a
GFlowNet as a Doob $h$-transform of a reference policy. For log-rewards
normalized to $[0,1]$, the resulting potentials are convex and nondecreasing
in $\beta$, with slope at most one. The Convex Doob GFlowNet builds these
properties into its architecture, combining fixed temperature basis functions
with learned, temperature-independent state coefficients. The Flexible Doob
GFlowNet is a less constrained alternative with a temperature-conditioned
residual. \looseness=-1

  \item \textbf{More accurate temperature response and extrapolation.}
  Compared with existing temperature-conditioned GFlowNets, the Convex Doob
  GFlowNet is as accurate within a standard training range and extrapolates
  much better beyond it (Figure~\ref{fig:main-temperature-result}). With a
  very wide training range, it is also clearly more accurate at cold
  temperatures inside the range. These gains hold under matched training
  time as well.

  \item \textbf{When extrapolation works.} Reliable extrapolation requires
  the training temperatures to cover a sufficient range. With enough coverage, our ablations show that convexity and the slope bound
work together. Relaxing either one degrades extrapolation.

  \item \textbf{First application to classical error-correcting codes.} To the best of
  our knowledge, we are the first to apply GFlowNets to generating classical
  protograph-lifted QC-LDPC codes~\citep{gallager1962ldpc,
  fossorier2004quasicyclic, tanner2004ldpc}.    For short codes and few decoding iterations, GFlowNets generate codes that
   outperform a degree-profile-matched progressive edge-growth (PEG)
   reference~\citep{hu2005peg} and are more diverse than those found by
   PPO~\citep{schulman2017ppo} and a genetic algorithm
   (GA)~\citep{elkelesh2019decoder}, which reach slightly lower error rates.
    Beyond the training range, at colder temperatures, Convex Doob slightly
   improves its code quality, while the other temperature-conditioned
   GFlowNets lose quality or rarely produce valid codes.
\end{enumerate}

\section{Background and Problem Setup}

\subsection{GFlowNets}

Let $G=(\mathcal S,\mathcal A)$ be a finite directed acyclic graph (DAG) with
state set $\mathcal S$ and legal transitions
$\mathcal A\subseteq\mathcal S\times\mathcal S$. We write $s\to s'$ for
$(s,s')\in\mathcal A$, and denote the parents and children of $s$ by
$\operatorname{Pa}(s)$ and $\operatorname{Ch}(s)$. The DAG has a unique initial state $s_0$ and a set of terminal states
$\mathcal X\subseteq\mathcal S$, each connected to an auxiliary sink state
$s_f$; a terminal state can end the trajectory through this edge but may also
have other children. A complete trajectory is $\tau=(s_0,\ldots,s_n=x,s_f)$, and we write
$\tau\to x$ when $\tau$ terminates at $x$. The reward is
$R:\mathcal X\to\mathbb R_{>0}$.

A forward policy $P_F(s'\mid s)$ is a distribution over $\operatorname{Ch}(s)$,
and a backward policy $P_B(s\mid s')$ is a distribution over
$\operatorname{Pa}(s')$. Sampling from $P_F$ starting at $s_0$ induces a
distribution over complete trajectories,
$P_F(\tau)=\prod_{t=1}^{n+1}P_F(s_t\mid s_{t-1})$ with $s_{n+1}=s_f$, and a
terminal marginal $P_F^\top(x)=\sum_{\tau\to x}P_F(\tau)$. A GFlowNet learns
$P_F$ such that
\begin{equation}
  P_F^\top(x)=\frac{R(x)}{Z}, \qquad Z=\sum_{x'\in\mathcal X}R(x').
\end{equation}
This condition is characterized through \emph{flows}
\citep{bengio2021flow,bengio2023foundations}: nonnegative state and edge flows
$F(s)$ and $F(s\to s')$ whose inflow and outflow agree at every intermediate
state. If the terminal edges carry $F(x\to s_f)=R(x)$, then $F(s_0)=Z$, and the
policies $P_F(s'\mid s)=F(s\to s')/F(s)$ and
$P_B(s\mid s')=F(s\to s')/F(s')$ recover the target exactly. Equivalently, on
every edge $s\to s'$ with $s'\neq s_f$, the flow satisfies detailed balance,
\begin{equation}
  F(s)\,P_F(s'\mid s)=F(s')\,P_B(s\mid s').
  \label{eq:detailed-balance}
\end{equation}
We train with trajectory balance (TB)~\citep{whitammer2022trajectory}, which
enforces this condition along complete trajectories; its
temperature-conditioned form is given in Section~\ref{sec:training}. Other
balance-based objectives, such as detailed balance~\citep{bengio2023foundations},
can be used in the same way.

\subsection{Problem Setup}

Define the energy $E(x):=-\log R(x)$. For an inverse temperature $\beta\ge0$,
the tempered reward is $R_\beta(x)=e^{-\beta E(x)}=R(x)^\beta$. Setting
$\beta=1$ recovers the original reward, $\beta=0$ gives a uniform target over
$\mathcal X$, and the low-temperature limit $\beta\to\infty$ concentrates all
mass on the maximum-reward states. A temperature-conditioned GFlowNet
represents, for every $\beta$, a Markovian flow $F_\beta$ with terminal
boundary condition $F_\beta(x\to s_f)=e^{-\beta E(x)}$, together with its
policies $P_F^\beta$ and $P_B^\beta$.

We take the backward policy to be temperature-invariant on all edges between
non-sink states, that is, $P_B^\beta(s\mid s')=P_B(s\mid s')$ for every
$s'\neq s_f$ and every $\beta$; the terminal edges carry the tempered rewards
themselves. This is well defined, since the terminal flows and $P_B$
together determine $F_\beta$. We assume that every state lies on a complete
trajectory and that $P_B$ is positive on every edge, so all state flows are
positive. This choice costs no expressivity: any $P_B$ that is positive on every edge
admits a forward policy that samples exactly from the target, so the choice
of $P_B$ is a gauge freedom, a choice among equivalent descriptions of the
same target. Sharing one $P_B$ fixes this gauge in the same way at every
temperature (Appendix~\ref{app:conditioned-pb} discusses conditioning it on
$\beta$). Detailed balance~\eqref{eq:detailed-balance} then gives, for
$s'\neq s_f$,
\begin{equation}
  P_F^\beta(s'\mid s)=P_B(s\mid s')\,\frac{F_\beta(s')}{F_\beta(s)},
  \label{eq:pf-from-flows}
\end{equation}
so all temperature dependence of the forward policy enters through the state
flows $F_\beta$. Designing a good temperature-conditioned GFlowNet therefore
reduces to two questions: what structure does the family $\{F_\beta\}$ have,
and how can this structure be exploited? We address them in turn.

\section{Temperature Geometry and Doob Potentials}

This section answers the first question in three steps.
Section~\ref{sec:state-flows} shows that, with a shared backward policy,
every state flow is the Laplace transform of one temperature-independent
measure over the terminal objects reachable from that state
(Proposition~\ref{prop:laplace-representation}). Its logarithm, the Doob
potential, is therefore a cumulant generating function, which is convex in
$\beta$ (Corollary~\ref{cor:convex-temperature-geometry}).
Section~\ref{sec:doob-representation} shows that the forward policy at any
temperature is a Doob $h$-transform of the policy at $\beta=0$
(Proposition~\ref{prop:doob-representation}), in which the temperature
enters only through the potentials of the successor states
(Corollary~\ref{cor:successor-state-form}). Section~\ref{sec:global-scaling}
uses this form to show what global logit scaling cannot represent
(Proposition~\ref{prop:global-scaling-limitation}). Section~\ref{sec:doob-gfn}
then answers the second question by parameterizing exactly these successor
potentials, with the geometry of Corollary~\ref{cor:convex-temperature-geometry}
built in.

\subsection{Temperature Geometry of State Flows}
\label{sec:state-flows}

The flow through a state collects the rewards of the terminal objects
reachable from it. With a temperature-invariant backward policy, the weights
of these contributions are the same at every temperature, and only the
rewards themselves change.

\begin{lemma}[Backward flow recursion]
\label{lem:backward-flow-recursion}
For every state $s\neq s_f$,
\begin{equation}
  \begin{aligned}
    F_\beta(s) ={}& \mathbf 1\{s\in\mathcal X\}\,e^{-\beta E(s)}\eqbreak
    + \sum_{s'\in\operatorname{Ch}(s)\setminus\{s_f\}} P_B(s\mid s')\,F_\beta(s').
  \end{aligned}
  \label{eq:backward-flow-recursion}
\end{equation}
\end{lemma}

The proof is given in Appendix~\ref{app:proof_lemma1}. Thus $F_\beta$ is obtained by propagating the temperature-dependent terminal
rewards upward through a temperature-independent backward operator. The
source term accounts for terminal states that also have children other than
$s_f$. Unrolling this recursion motivates the \emph{backward path weight}
\begin{equation}
  \nu_s(x)=\sum_{\tau:\,s\rightsquigarrow x}\ \prod_{(u\to v)\in\tau}P_B(u\mid v),
  \label{eq:backward-path-weight}
\end{equation}
where the sum runs over all directed paths from $s$ to $x$ that do not visit
$s_f$, including the length-$0$ path with weight $1$ when $s=x$. Since $P_B$
does not depend on $\beta$, neither does $\nu_s$.

\begin{proposition}[Laplace representation of state flows]
\label{prop:laplace-representation}
For every state $s\neq s_f$,
\begin{equation}
  F_\beta(s)=\sum_{x\in\mathcal X}\nu_s(x)\,e^{-\beta E(x)}
            =\int_{\mathcal X}e^{-\beta E(x)}\,\nu_s(\mathrm dx).
  \label{eq:laplace-sum}
\end{equation}
\end{proposition}

The proof is given in Appendix~\ref{app:proof_1}.   Normalizing the weights $\nu_s$ gives a distribution over the terminal
  states reachable from $s$. With $\mathcal X_s$ the set of these states,
  $F_0(s)=\nu_s(\mathcal X_s)$, and the normalized measure
  $\mu_s(\mathrm dx)=\nu_s(\mathrm dx)/\nu_s(\mathcal X_s)$ satisfies
\begin{equation}
  \frac{F_\beta(s)}{F_0(s)}=\mathbb E_{X\sim\mu_s}\!\left[e^{-\beta E(X)}\right].
  \label{eq:F-ratio}
\end{equation}

\begin{definition}[Doob potential]
\label{def:doob-potential}
For each state $s$, the \emph{Doob potential} is
\begin{equation}
  G_\beta(s):=\log\frac{F_\beta(s)}{F_0(s)}
             =\log\mathbb E_{X\sim\mu_s}\!\left[e^{-\beta E(X)}\right].
  \label{eq:doob-potential}
\end{equation}
\end{definition}

$G_\beta(s)$ is the cumulant generating function of $-E(X)$ under $\mu_s$,
which yields the following geometry.

\begin{corollary}[Convex temperature geometry]
\label{cor:convex-temperature-geometry}
Let $\mu_{s,\beta}(\mathrm dx)\propto e^{-\beta E(x)}\,\mu_s(\mathrm dx)$ be
the exponentially tilted measure. Then
\begin{equation}
  \begin{aligned}
    \partial_\beta G_\beta(s) &= -\mathbb E_{\mu_{s,\beta}}[E(X)],\\
    \partial_\beta^2 G_\beta(s) &= \operatorname{Var}_{\mu_{s,\beta}}\bigl(E(X)\bigr) \ge 0.
  \end{aligned}
  \label{eq:doob-derivatives}
\end{equation}
Consequently, $\beta\mapsto G_\beta(s)$ is convex with $G_0(s)=0$ for every
state $s$.
\end{corollary}
 \subsection{Doob Representation}
 \label{sec:doob-representation}

For every state $s\neq s_f$, define $h_\beta(s):=F_\beta(s)/F_0(s)=e^{G_\beta(s)}$.
Since a terminal state may also have children other than $s_f$, we assign
each outgoing edge its own $h$-value,
\begin{equation}
  h_\beta(s\to s') :=
  \begin{cases}
    h_\beta(s'), & s'\neq s_f,\\[2pt]
    e^{-\beta E(s)}, & s'=s_f,
  \end{cases}
  \label{eq:edge-h}
\end{equation}
where the sink case is the ratio of terminal-edge flows
$F_\beta(s\to s_f)/F_0(s\to s_f)$. We write
$G_\beta(s\to s'):=\log h_\beta(s\to s')$.

\begin{proposition}[Doob representation]
\label{prop:doob-representation}
With a temperature-invariant backward policy, for every state $s\neq s_f$,
\begin{equation}
  \begin{aligned}
    h_\beta(s) &= \sum_{s'\in\operatorname{Ch}(s)} P_F^0(s'\mid s)\,h_\beta(s\to s'),\\
    P_F^\beta(s'\mid s) &= P_F^0(s'\mid s)\,\frac{h_\beta(s\to s')}{h_\beta(s)}.
  \end{aligned}
  \label{eq:doob-representation}
\end{equation}
\end{proposition}

The proof is given in Appendix~\ref{app:proof_2}. Relative to the reference
policy $P_F^0$, tempering is therefore a Doob $h$-transform, and all
temperature dependence is contained in $h_\beta$. Substituting the harmonic
relation for $h_\beta(s)$ in the denominator gives the following form.

\begin{corollary}[Successor-state form]
\label{cor:successor-state-form}
For every state $s\neq s_f$,
\begin{equation}
  \begin{aligned}
    P_F^\beta(s'\mid s)
    &= \frac{P_F^0(s'\mid s)\,e^{G_\beta(s\to s')}}
            {\sum_{y\in\operatorname{Ch}(s)} P_F^0(y\mid s)\,e^{G_\beta(s\to y)}}\\
    &= \operatorname{softmax}_{s'}\bigl(\log P_F^0(s'\mid s) + G_\beta(s\to s')\bigr).
  \end{aligned}
  \label{eq:softmax-form}
\end{equation}
\end{corollary}

This identity guides the design of the Doob GFlowNet. Its only
temperature-dependent term is $G_\beta(s\to s')$. For $s'\neq s_f$ it equals
the child potential $G_\beta(s')$, which is convex in $\beta$ by
Corollary~\ref{cor:convex-temperature-geometry}. For the stop action it is
known in closed form, $G_\beta(s\to s_f)=-\beta E(s)$, which is linear in
$\beta$ and therefore also convex.

\subsection{Limitation of Global Logit Scaling}
\label{sec:global-scaling}

Global logit scaling~\citep{kim2024logits} parameterizes
$P_{\mathrm{scale}}^\beta(a\mid s)=\operatorname{softmax}_a[\lambda(\beta)\,\ell(s,a)]$,
where the logits $\ell(s,a)$ do not depend on $\beta$.

\begin{proposition}[Expressivity limitation of global logit scaling]
\label{prop:global-scaling-limitation}
Under global logit scaling, for any state $s$ and actions $a,b$,
\begin{equation}
  \log\frac{P_{\mathrm{scale}}^\beta(a\mid s)}{P_{\mathrm{scale}}^\beta(b\mid s)}
  =\lambda(\beta)\bigl(\ell(s,a)-\ell(s,b)\bigr).
  \label{eq:global-scaling-log-odds}
\end{equation}
Hence all pairwise log-odds at a state are fixed multiples of the same
function $\lambda(\beta)$.
\end{proposition}

\begin{example}
\label{ex:small-tree-expressivity}
Consider a state whose children $a$, $b$, $c$ root subtrees with terminal
rewards $\{1,4\}$, $\{2,2\}$, and $\{1,1\}$. Their flows are $1+4^\beta$,
$2\cdot2^\beta$, and $2$, so
$\log\bigl(P_F^\beta(a\mid s)/P_F^\beta(b\mid s)\bigr)=\log\cosh(\beta\log2)$
and $\log\bigl(P_F^\beta(b\mid s)/P_F^\beta(c\mid s)\bigr)=\beta\log2$.
These are not proportional in $\beta$, so global logit scaling cannot
represent the temperature response even on this small tree;
Appendix~\ref{app:hypergrid-8d} gives a further example on an 8D HyperGrid.
\looseness=-1
\end{example}

\section{Doob GFlowNets}
\label{sec:doob-gfn}

\subsection{Successor-State Doob Parameterization}

Corollary~\ref{cor:successor-state-form} separates the forward policy into a
temperature-independent part and a successor-state potential. We
parameterize these two components with $b_\phi$ and $G_\theta$,
\begin{equation}
  P_{F,\theta}^{\beta}(s'\mid s)
  = \operatorname{softmax}_{s'}\bigl[b_\phi(s,s') + G_\theta(s',\beta)\bigr],
  \label{eq:parameterized-forward-policy}
\end{equation}
and learn them jointly with trajectory balance (Section~\ref{sec:training}). Stopping is an ordinary transition to a terminal copy of the state, and
parallel edges into the same successor share its potential
(Appendix~\ref{app:models}).
The potential $G_\theta$ depends only on the successor state and $\beta$, and
plays the role of the canonical potential
$G^\star(s,\beta):=G_\beta(s)$ from Definition~\ref{def:doob-potential}.

As $\beta\to\infty$, the slope of the canonical potential approaches the
highest log-reward reachable from the state, so the potential becomes
asymptotically linear  (see Eq.~\eqref{eq:asymptoticsa}). The simplest construction uses this and nothing more.
The \textbf{Flexible Doob GFlowNet} uses \looseness=-1

\begin{equation}
  G_{\mathrm{flex}}(s,\beta) = \beta\,q_\theta(s) + t(\beta)\,r_\theta\bigl(s,t(\beta)\bigr),
  \label{eq:flexible-doob-gfn}
\end{equation}
where $t(\beta)=\beta/(\beta+\beta_0)$, with a fixed constant $\beta_0>0$
that sets the temperature scale at which $t$ saturates, $q_\theta(s)\in(0,1)$ supplies a linear leading term, and
$r_\theta$ is a bounded temperature-conditioned residual. Since $t(\beta)$
saturates at $1$, the residual contributes at most a bounded offset, and
$G_{\mathrm{flex}}$ is asymptotically linear in the low-temperature limit.
The full construction is given in Appendix~\ref{app:flexible-doob}.

\subsection{The Convex Doob GFlowNet}
\label{sec:convex-doob}

We now build the geometry of $G^\star$ directly into the architecture. Write
the utility as $U(x)=-E(x)=\log R(x)$. For bounded rewards, we rescale $U$ so
that $U(x)\in[0,1]$, and measure $\beta$ in the rescaled units. Then
$G^\star(s,\beta)=\log\mathbb E_{\mu_s}\bigl[e^{\beta U(X)}\bigr]$, and since
$\partial_\beta G^\star(s,\beta)=\mathbb E_{\mu_{s,\beta}}[U(X)]$,
Corollary~\ref{cor:convex-temperature-geometry} gives
\begin{equation}
  \begin{aligned}
    &G^\star(s,0)=0, \qquad \partial_\beta^2 G^\star(s,\beta)\ge 0,\eqsep
    0\le\partial_\beta G^\star(s,\beta)\le 1.
  \end{aligned}
  \label{eq:canonical-potential-properties}
\end{equation}

Since $e^{G^\star(s,\beta)}=\mathbb E_{\mu_s}\bigl[e^{\beta U(X)}\bigr]$, a
literal parameterization would discretize $\mu_s$ as a mixture of
exponentials with softmax weights. Every weight is then positive, however
small, so at low temperature every potential grows at the rate of the
largest atom, which exceeds the best utility reachable from most states, and
extrapolation fails (Appendix~\ref{app:convex-doob}). We therefore
parameterize the slope directly: an initial linear slope plus nonnegative
slope increments that switch on at fixed temperatures, which together share
a slope budget of one. The network outputs logits $\eta_\theta(s)$, which
are mapped to coefficients on the simplex,
$\bigl(c_I(s),c_1(s),\ldots,c_K(s),c_R(s)\bigr)=\operatorname{softmax}\eta_\theta(s)$,
and \looseness=-1
\begin{equation}
  G_\theta(s,\beta) = c_I(s)\,\beta + \sum_{j=1}^{K}c_j(s)\,B_j(\beta),
  \label{eq:doob-term-basis}
\end{equation}
where $c_I$ is the initial slope and each $c_j$ is a slope increment. The
reserve coefficient $c_R$ does not enter $G_\theta$; it holds back the
unused part of the budget, so the limiting slope $1-c_R(s)$ is learned for
each state and can fall below one, as the true slope does for states that
cannot reach an optimal object. Since the slope is additive in the
coefficients, a small change in them changes it only slightly. The fixed basis functions satisfy
\begin{equation}
  \begin{aligned}
    &B_j(0)=B_j'(0)=0,\eqsep
    0\le B_j'(\beta)\le 1, \qquad B_j''(\beta)\ge 0,
  \end{aligned}
  \label{eq:basis-properties}
\end{equation}
so each one adds between zero and one unit of slope, without ever
decreasing it.

\begin{proposition}[Geometry of the Convex Doob GFlowNet]
\label{prop:convex-doob-geometry}
For every state $s$, the potential $G_\theta(s,\cdot)$ satisfies the
properties~\eqref{eq:canonical-potential-properties}. It vanishes at
$\beta=0$, is convex and nondecreasing, and has slope at most~$1$.
\end{proposition}

The proof is given in Appendix~\ref{app:proof_4}. The Convex Doob GFlowNet
thus matches the geometry of the true temperature
response~\eqref{eq:canonical-potential-properties} by construction, without
requiring recovery of $\nu_s(\mathrm dx)$. These properties are necessary
but not sufficient: the canonical potential is guaranteed to satisfy them,
so they narrow the space of learned responses without excluding the correct
one, but many other potentials satisfy them too. Which one the model learns
is determined by the training data through trajectory balance, and
Section~\ref{sec:hypergrid} examines when this is enough for reliable
extrapolation.

\subsection{Joint Training with Trajectory Balance}
\label{sec:training}

Because the forward policy is parameterized directly, we train with TB on
the tempered reward. For a sampled $\beta$ and a complete trajectory
$\tau=(s_0,\ldots,s_n=x,s_f)$,
\begin{equation}
  \begin{aligned}
    \mathcal L_{\mathrm{TB}}(\tau,\beta)
    = \Bigl[&\log Z_\beta
      + \sum_{t=1}^{n+1}\log P_{F,\theta}^{\beta}(s_t\mid s_{t-1})\eqbreak
      - \beta\log R(x)
      - \sum_{t=1}^{n}\log P_{B,\psi}(s_{t-1}\mid s_t)\Bigr]^2,
  \end{aligned}
  \label{eq:conditional-tb}
\end{equation}
where $Z_\beta$ is a learned temperature-conditioned normalizing constant.
For the Doob GFlowNets, the backward policy $P_{B,\psi}$ may be learned,
but, as the theory requires, it is not conditioned on $\beta$;
Appendix~\ref{app:conditioned-pb} reports the effect of conditioning it.

\section{Experiments}

We first study HyperGrid, where the exact temperature response can be
computed, comparing all methods over a standard and a very wide training
range, under matched training time, and across different amounts of training
coverage. We then ablate the geometric constraints of the Convex Doob
GFlowNet and test whether the results transfer to the TF-Bind-8 sequence
design task. Finally, we apply Doob GFlowNets to generating protograph-lifted
quasi-cyclic (QC) LDPC codes, comparing them with existing
temperature-conditioned GFlowNets, PPO, a genetic algorithm (GA), and a degree-profile-matched PEG reference.

\subsection{Experimental Setup}

\paragraph{Methods and training.}
We compare the Convex and Flexible Doob GFlowNets with the Layer, Logit, and
Layer + Logit GFlowNets of~\citet{kim2024logits} (Appendix~\ref{app:baselines}).
All methods are trained with trajectory balance (Section~\ref{sec:training})
and, unless stated otherwise, receive the same number of updates and
trajectories. In the main 4D HyperGrid comparisons, each method's learning rate and
backward policy are selected on one development map per reward family,
using ID temperatures only, and the baselines may additionally condition
their learned backward policy on $\beta$. The selected configuration is
then retrained with new seeds on separate confirmation maps and evaluated
there. The coverage sweep and the
ablations use one fixed configuration for all methods, and TF-Bind-8 and
QC-LDPC follow their own selection procedures
(Appendix~\ref{app:experimental-setup}).

\paragraph{Metrics.}
When the DAG can be enumerated, we compute the complete terminal distribution
$p_\theta^\beta$ by exact probability propagation through the DAG, and
report its total variation (TV) distance to the tempered target
$p_\star^\beta$,
\begin{equation}
  \operatorname{TV}(\beta)
  = \frac{1}{2}\sum_{x\in\mathcal X}
    \bigl|p_\theta^\beta(x)-p_\star^\beta(x)\bigr|.
  \label{eq:tv}
\end{equation}
To summarize a range of temperatures, we average over a finite grid
$\mathcal B$,
$\overline{\operatorname{TV}}(\mathcal B)
 =|\mathcal B|^{-1}\sum_{\beta\in\mathcal B}\operatorname{TV}(\beta)$.
We call temperatures inside the training range in-distribution (ID) and those
outside it out-of-distribution (OOD).

\subsection{HyperGrid}
\label{sec:hypergrid}

\paragraph{Environment.}
We use a four-dimensional HyperGrid with $16$ positions per coordinate. From
each state, the agent either increments one coordinate or stops, so all
$65{,}536$ grid points are possible outcomes and the target can be computed
exactly. The utility, the log-reward, is the maximum over a set of equal-height
Gaussian peaks and lies in $(0,1]$, and we use maps with four and sixteen peaks
(Appendix~\ref{app:hypergrid-maps}).

\paragraph{Standard training range.}
We first train on $\beta\in[0,24]$ and evaluate up to $\beta=96$. As shown in
Figure~\ref{fig:main-temperature-result}, all methods except the Logit
GFlowNet achieve low TV in the ID regime, but they diverge sharply beyond it.
Convex Doob keeps its error low and stable on both families and still fits
the target well at $\beta=96$, four times the training upper bound. Flexible
Doob stays accurate just beyond the training range, but its error grows
steadily as the temperature decreases further, while the Layer and Layer +
Logit GFlowNets degrade rapidly, with TV approaching~1. The Logit GFlowNet,
already inaccurate in the ID regime, stays at an intermediate error
throughout. Similar ID accuracy therefore does not imply similar
extrapolation.

\begin{figure}[t]
  \centering

    \includegraphics[width=\columnwidth]{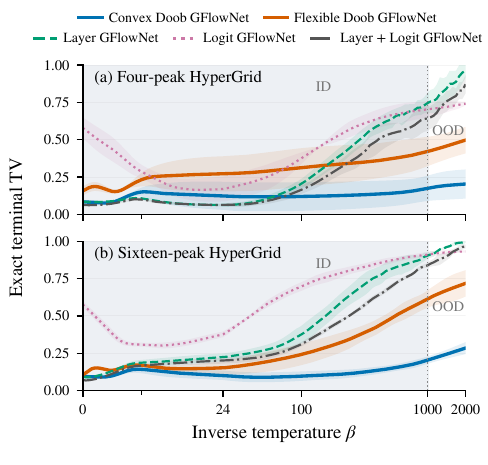}

  \caption{%
    Exact terminal TV on (a) the four-peak and (b) the sixteen-peak HyperGrid
    for models trained on $\beta\in[0,1000]$ (ID, shaded) and evaluated up to
    $\beta=2000$ (OOD). The $\beta$ axis is linear up to $24$ and logarithmic
    beyond. Curves average five seeds within each of four confirmation maps
    and then average the maps; shaded bands show one standard deviation
    across the four map means, not across seeds.
  }
  \label{fig:wide-range}
\end{figure}

\paragraph{Wide training range.}
We next train on $\beta\in[0,1000]$ and evaluate up to $\beta=2000$, on the
four confirmation maps of each family (Figure~\ref{fig:wide-range};
Appendix~\ref{app:hypergrid-maps}). At warm temperatures, all methods except
the Logit GFlowNet are similarly accurate, and on four peaks the Layer and
Layer + Logit GFlowNets are more accurate than Convex Doob. The methods
separate at cold temperatures. At cold temperatures within the training range, $\beta\in\{96,384,1000\}$,
Convex Doob reaches a mean TV of $0.14$ on both families, against $0.36$
and $0.42$ for the next-best method on four and sixteen peaks. Beyond the
training range, at $\beta\in\{1250,1500,2000\}$, it reaches $0.20$ and
$0.26$, against $0.47$ and $0.68$. The baselines therefore
fit cold temperatures poorly even inside a wide training range, while the
fixed temperature dependence of Convex Doob stays accurate there.

\paragraph{Training-time-matched comparison.}
Because Doob GFlowNets evaluate a potential at every child state, equal
updates do not mean equal compute. We therefore also compare all methods
under a fixed 360-second training budget on a dedicated NVIDIA RTX 5080, using the
configurations selected for the standard range
(Appendix~\ref{app:compute-matched}). At this budget, Convex Doob has the
lowest OOD error on both families, even though it completes the fewest
updates. In the ID regime, all methods except the Logit GFlowNet are
similarly accurate.

\paragraph{Effect of training coverage.}
How wide must the training range be for extrapolation to work? We train both
Doob GFlowNets on $\beta\in[0,B]$ for $B$ between $2$ and $24$, using one fixed configuration on the development maps, and measure their mean TV over the same OOD range
$\beta\in(24,96]$ (solid lines in Figure~\ref{fig:mechanistic-ablation};
details in Appendix~\ref{app:selection-training}). A larger $B$ therefore
means both more training coverage and a shorter extrapolation distance. With
very narrow training ranges ($B\le4$), neither variant extrapolates, and both
have OOD error close to~1. The error of Convex Doob then drops sharply by
$B=6$ and stays below $0.1$ from $B=14$ on, on both reward families. Flexible
Doob improves more slowly and still has an error of about $0.43$ and $0.25$ at
$B=24$.

Both variants grow linearly in $\beta$ at low temperature, as the exact
potential does (Appendix~\ref{app:convex-doob}). Since they nonetheless
extrapolate very differently, this shared form is not enough on its own; the
ablations below examine the roles of convexity and the slope bound.

\subsection{Mechanistic Ablations}
\label{sec:ablations}

\begin{figure}[t]
  \centering

    \includegraphics[width=\columnwidth]{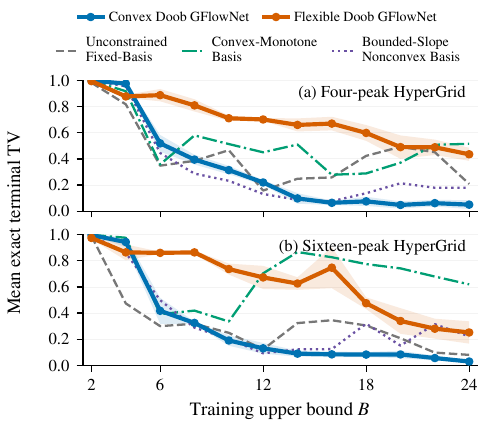}

  \caption{%
  Mean OOD TV over $\beta\in(24,96]$ for models trained on $\beta\in[0,B]$, on
  the (a) four-peak and (b) sixteen-peak development maps. Solid lines show
  the Doob GFlowNets and dashed or dotted lines ablations of Convex Doob;
  means over three seeds, with one-standard-deviation bands for the two Doob
  GFlowNets.
}
  \label{fig:mechanistic-ablation}
\end{figure}

We ablate Convex Doob under the coverage protocol above, keeping the same
temperature basis and shared child potentials while relaxing the constraints
on the coefficients. The Unconstrained Fixed-Basis variant allows signed
coefficients without any slope bound. The Convex-Monotone Basis variant keeps
nonnegative coefficients but removes the slope bound, so the slope can
exceed~$1$. The Bounded-Slope Nonconvex Basis variant keeps the slope bounded
but no longer requires it to be nondecreasing in $\beta$, which allows
nonconvex responses.

The benefit of these constraints depends on training coverage
(Figure~\ref{fig:mechanistic-ablation}). At narrow coverage, several variants
outperform the full model. With broader coverage, the full model has the
lowest mean OOD error on both families for all $B\ge16$. Removing the slope bound leads to large errors, especially on sixteen peaks,
while keeping the bound without convexity works well at intermediate coverage
but its error rises and fluctuates at broader ranges. Under broader coverage,
neither relaxed variant matches the full model.

Why do the variants differ beyond the training range? Keeping each model up
to $\beta=B$ and replacing only its response beyond $B$ with the exact one
reduces the TV at $\beta=96$ to about $0.02$ for every variant and improves
it in $359$ of the $360$ models, so the error lies in how the models
continue beyond the training range. For the relaxed variants, most of it
comes from the asymptotic slope, which Convex Doob learns most accurately;
the slope error alone, however, does not predict which training ranges
suffice (Appendix~\ref{app:slope-diagnostics}).

The results depend little on where the basis functions are placed or how
wide they are, and most of the gain from more basis functions is reached
with four (Appendix~\ref{app:basis-sensitivity}).
\looseness=-1

\subsection{TF-Bind-8}

On TF-Bind-8~\citep{trabucco2022designbench}, the GFlowNets generate DNA
sequences of length eight, with rewards given by their binding affinity to a
transcription factor. We train on $\beta\in[0,48]$ and evaluate up to
$\beta=384$, using the exact TV over all $65{,}536$ sequences, a strict
criterion in which small errors on many sequences add up. Under it, every
method already has a TV of $0.23$ to $0.28$ at the end of the training
range. The Doob parameterization shapes the response beyond the training
range, so it cannot remove an error that is already present at its edge,
and the TV of every method grows beyond it. Convex Doob's grows the least:
at $\beta=384$, its TV is $0.610\pm0.025$, against $0.848$ to $0.897$ for
the other methods. Flexible Doob matches the target mean reward
there but concentrates on far too few sequences, so its TV stays high
(Appendix~\ref{app:tfbind8}).

\subsection{QC-LDPC Error-Correcting Code Generation}

\begin{figure*}[t]
  \centering
  \includegraphics[width=\textwidth]{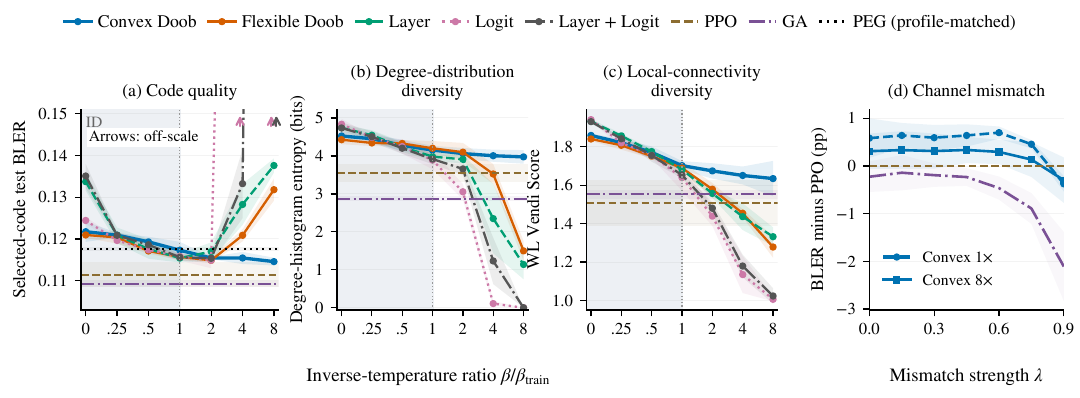}
  \caption{%
    QC-LDPC code generation on the Rayleigh channel, with
    $\beta_{\mathrm{train}}$ the upper end of the training range. Panels
    (a)--(c) are plotted against $\beta/\beta_{\mathrm{train}}$ (ID shaded).
    (a) Test BLER of the selected code (lower is better); arrows mark
    off-scale values, including libraries with no valid code, which are
    assigned BLER~1. (b) Entropy of the degree compositions across a library
    and (c) Vendi score of Weisfeiler--Lehman graph features, two measures of
    structural diversity computed over all proposals in a library, including
    invalid ones (higher is more diverse). Horizontal lines show PPO, GA,
    and, in (a), PEG codes built from the degree sequences of Convex Doob
    samples at $\beta/\beta_{\mathrm{train}}=1$. (d) BLER relative to PPO, in
    percentage points, under channel mismatch of strength $\lambda$ (lower is
    better), for codes selected again, by calibration on the mismatched channel,
    from Convex Doob libraries sampled at
    $\beta/\beta_{\mathrm{train}}=1$ and $8$ (labeled $1\times$ and $8\times$)
    and from GA libraries.
    Curves and bands show the mean and one standard deviation over three
    seeds.
  }
  \label{fig:qcldpc-rayleigh}
\end{figure*}

We next apply GFlowNets to the design of error-correcting codes. A binary
code protects $k$ message bits by transmitting $n>k$ bits that satisfy
parity checks, each requiring a subset of the bits to have an even sum, and
the receiver uses violated checks to correct errors. Low-density
parity-check (LDPC) codes~\citep{gallager1962ldpc} are decoded by passing
messages along the graph that connects bits and checks, so their error rate
depends strongly on which bits each check connects, and finding a good
structure is a hard combinatorial problem. Since the best code depends on
the channel and decoder, a library of diverse good codes is also useful in
practice. We generate protograph-lifted quasi-cyclic (QC) LDPC
codes~\citep{fossorier2004quasicyclic, tanner2004ldpc}, in which each one of
a small binary base matrix is expanded into a cyclically shifted identity
block (Appendix~\ref{app:ldpc-background}). The GFlowNet chooses the support of an
$8\times16$ base matrix column by column, and the base matrix is lifted by a
factor of~$4$ to a rate-$1/2$ code of length $64$. The reward is based on the block error rate (BLER) of the code under belief
propagation with ten iterations on a Rayleigh fading channel. We train on $\beta\in[0,\beta_{\mathrm{train}}]$, where the value of the
training boundary $\beta_{\mathrm{train}}$ is given in
Appendix~\ref{app:qcldpc}.

The GFlowNets are trained directly on simulated BLER. We compare them with
PPO~\citep{schulman2017ppo}, a genetic algorithm
(GA)~\citep{elkelesh2019decoder}, and a progressive
edge-growth (PEG) reference~\citep{hu2005peg}, which adds edges greedily to favor large local girth and is built from the
degree sequences of Convex Doob samples at $\beta/\beta_{\mathrm{train}}=1$. All methods receive the same number of candidate codes and the same number
of simulated frames per valid code; Appendix~\ref{app:qc-cost} reports the
realized simulation work and runtimes. For every method, we draw libraries of $64$ candidate codes, select the
best valid code in each on separate calibration simulations, and report its
BLER on independent test simulations. We measure the structural diversity of the generated codes
through the variety of their column-degree compositions and of their local
connectivity, using a degree-histogram entropy and a Weisfeiler--Lehman Vendi
score (Appendix~\ref{app:qcldpc}). Table~\ref{tab:qcldpc-summary} summarizes all code experiments.

Figure~\ref{fig:qcldpc-rayleigh} shows how code quality and diversity change
with temperature. Within the training range, all temperature-conditioned
GFlowNets trade diversity for quality as $\beta$ increases, and around the
training boundary their codes match or outperform PEG (a). Beyond the
training range, Convex Doob continues to improve slightly and approaches PPO
and GA, while its diversity decreases only mildly and stays above both (b,
c). The other GFlowNets lose quality. Flexible Doob and Layer stay valid but
lose diversity as well, and the Logit and Layer + Logit GFlowNets often
produce no valid code at all. PPO and GA reach the lowest error rates, with less
diverse codes. The difference in diversity persists when codes of matched quality are
compared: within a common band of calibration BLER, the degree compositions
of Convex Doob codes remain more diverse than those of PPO and GA
(Appendix~\ref{app:qc-diversity}). When the best code in each library is selected again by calibration on
the mismatched channel, without retraining, the Convex Doob libraries yield a lower mean BLER than PPO at the strongest tested mismatch,
while GA remains better across the tested range (d).

A trained temperature-conditioned GFlowNet provides many quality--diversity
operating points without retraining, whereas PPO and GA, as configured here,
produce one per run. The same reuse extends across code configurations. A
single Convex Doob model trained jointly on rates $1/3$, $1/2$, and $2/3$
generates codes at all three, with selected-code BLER improving with $\beta$
and staying at or below its training-boundary level beyond the training range
(Figure~\ref{fig:qcldpc-crossrate}, Appendix~\ref{app:qcldpc}). Results on an
AWGN channel and for longer codes of length $192$ and $256$ are given in the
same appendix; for the longer codes, PPO and GA reach a lower error rate by a
larger margin, while Convex Doob remains far more diverse.

\section{Related Work}

\paragraph{GFlowNets.}
GFlowNets~\citep{bengio2021flow, bengio2023foundations} sample combinatorial
objects for probabilistic modeling~\citep{zhang2022discrete} and
optimization~\citep{zhang2023flows}, with applications ranging from drug
discovery~\citep{bengio2021flow, jain2023multiobjective,
nica2022generalization,
pan2024pretraining}, phylogenetic inference~\citep{zhou2024phylogfn}, and
structure learning~\citep{deleu2022bayesian, deleu2023joint} to red teaming
and finetuning of language models~\citep{lee2025diverseattacks,
kwon2026stable,
hu2024amortizing, younsi2025accurate,
venkatraman2024amortizing}. Much work has
focused on improving their training efficiency~\citep{whitammer2023variational, pan2024pretraining, pan2023localcredit,
kim2025teachers, malek2026loss,
madan2025sibling,
dallantonia2026divergent,
dallantonia2026boosted}.

\paragraph{Balancing reward and diversity.}
Fewer works address how to adjust the balance between reward and diversity
without retraining~\citep{kim2024logits, zhang2023scheduling, lau2024qgfn}.
Conditional GFlowNets~\citep[Section~4.4]{bengio2023foundations} sample from
a family of tempered distributions by conditioning the policy on
temperature, through state augmentation~\citep{zhang2023scheduling} or
learned logit scaling~\citep{kim2024logits}. Logit scaling restricts every
action to the same temperature profile
(Proposition~\ref{prop:global-scaling-limitation}), while state augmentation
leaves the response unconstrained; in our experiments, both extrapolate
poorly beyond the training temperatures
(Figure~\ref{fig:main-temperature-result}).

\paragraph{Doob transforms.}
The Doob $h$-transform~\citep{doob1957conditional} reweights a Markov process
by a potential on its future, and underlies linearly solvable optimal control~\citep{todorov2007linearly},
twisted particle filters~\citep{whiteley2014twisted}, twisted sequential
Monte Carlo for language models~\citep{zhao2024probabilistic}, and the
fine-tuning of diffusion models~\citep{denker2024deft}. Learned potentials
over intermediate states also appear in GFlowNets for partial
inference~\citep{pan2023localcredit, jang2024learning}. We use it to describe a whole family of
tempered targets. With a backward policy shared across temperatures, every
member is an $h$-transform of the same reference policy, with potentials that
are cumulant generating functions of one temperature-independent measure.
The resulting convexity and slope bound describe how the policy depends on
$\beta$, and they are what our architecture builds in to extrapolate across
temperatures.

\paragraph{Learned code design.}
Codes for error correction have been designed with genetic
algorithms~\citep{elkelesh2019decoder} and reinforcement
learning~\citep{zhang2018ldpcrl,
lee2026zerocode} or differentiable optimization of the parity-check
matrix~\citep{choukroun2024learning}, while classical
constructions such as PEG~\citep{hu2005peg} build codes from criteria on
the code graph. Concurrently with our work, GFlowQEC~\citep{batista2026gflowqec} applies
GFlowNets to quantum LDPC codes, sampling lifted-product codes in proportion
to a power of a distance-based score. To our knowledge, ours is the first
application of GFlowNets to classical error-correcting codes.

\section{Conclusion}

We showed that, with a temperature-invariant backward policy, tempering a
GFlowNet acts as a Doob $h$-transform governed by potentials that are convex
in $\beta$ with a bounded slope. Building this structure into its
architecture, the Convex Doob GFlowNet extrapolates much further beyond its
training temperatures than existing temperature-conditioned GFlowNets. In
the first application of GFlowNets to classical error-correcting codes, it generates
competitive and diverse QC-LDPC codes across temperatures and code rates.

Extrapolation works once the training temperatures cover a sufficient range;
from very narrow ranges, neither Doob variant extrapolates. On TF-Bind-8, all methods already fit the target only approximately inside
the training range, and Convex Doob degrades the least beyond it. Future work could adapt the basis dictionary to
each task, vary code rate and length independently, and condition on the
lifting factor and channel, so that one model amortizes code design across
more settings.

\subsubsection*{AI use statement}

In this work, we used generative AI tools to help develop theoretical models or conceptual frameworks, formulate mathematical claims, assist in the writing of proofs, implement methods, design or provide feedback on research methodology or experiments, assist with translation, interpret results, and support qualitative and thematic data analysis. We have not used generative AI tools to provide critical ingredients for proving mathematical claims, propose or refine hypotheses. The tasks of generating synthetic datasets and cleaning and reformatting datasets are not applicable to this work.
We have reviewed all AI-assisted work. Specifically, we manually checked all proofs in the theoretical sections and conducted a manual review of the core implementation code. We also reproduced the results on different devices.
We take responsibility for the final content of this work, including text, claims or artifacts produced with the aid of generative AI.

\subsubsection*{Acknowledgements}
Some experiments were run on the MBZUAI HPC cluster.

\bibliography{verified_references}

\onecolumn
\appendix
\section*{Appendix}

\etocdepthtag.toc{mtappendix}
\etocsettagdepth{mtmain}{none}
\etocsettagdepth{mtappendix}{subsection}
\etocsettocstyle{\section*{Contents}}{}

\begingroup
\setlength{\parskip}{5pt}
\small
\tableofcontents
\endgroup

\clearpage

\section{Theory}
\label{app:theory}

\subsection{Proof of Lemma~\ref{lem:backward-flow-recursion}}
\label{app:proof_lemma1}

\begin{proof}
Fix a state $s\neq s_f$. By flow conservation,
\begin{equation*}
  F_\beta(s)=\sum_{s'\in\operatorname{Ch}(s)}F_\beta(s\to s').
\end{equation*}
For every edge $s\to s'$ with $s'\neq s_f$, detailed
balance~\eqref{eq:detailed-balance} and the temperature-invariant backward
policy give
\begin{equation*}
  F_\beta(s\to s')=P_B(s\mid s')\,F_\beta(s').
\end{equation*}
If $s\in\mathcal X$, the terminal edge $s\to s_f$ carries the flow
$e^{-\beta E(s)}$; otherwise, no such edge exists. Separating the terminal
edge from the remaining outgoing edges yields~\eqref{eq:backward-flow-recursion}.
\end{proof}

\subsection{Proof of Proposition~\ref{prop:laplace-representation}}
\label{app:proof_1}

\begin{proof}
We proceed by induction over the states $s\neq s_f$ in reverse topological
order. Assume the representation~\eqref{eq:laplace-sum} holds for every
non-sink child $s'\in\operatorname{Ch}(s)\setminus\{s_f\}$. By
Lemma~\ref{lem:backward-flow-recursion},
\begin{equation}
  \begin{aligned}
    F_\beta(s)
    &= \mathbf 1\{s\in\mathcal X\}\,e^{-\beta E(s)}
       + \sum_{s'\in\operatorname{Ch}(s)\setminus\{s_f\}} P_B(s\mid s')
         \sum_{x\in\mathcal X}\nu_{s'}(x)\,e^{-\beta E(x)}\\
    &= \sum_{x\in\mathcal X}
       \Bigl[\mathbf 1\{s=x\}
       + \sum_{s'\in\operatorname{Ch}(s)\setminus\{s_f\}} P_B(s\mid s')\,\nu_{s'}(x)
       \Bigr] e^{-\beta E(x)}.
  \end{aligned}
\end{equation}
The paths from $s$ to $x$ that avoid $s_f$ split into two disjoint classes:
the length-$0$ path, which exists only if $s=x$ and has weight $1$, and
paths of positive length, each of which passes first through exactly one
non-sink child $s'$. Hence
\begin{equation}
  \nu_s(x) = \mathbf 1\{s=x\}
  + \sum_{s'\in\operatorname{Ch}(s)\setminus\{s_f\}} P_B(s\mid s')\,\nu_{s'}(x),
\end{equation}
so the bracketed term equals $\nu_s(x)$, and
$F_\beta(s)=\sum_{x\in\mathcal X}\nu_s(x)\,e^{-\beta E(x)}$.
The base case consists of states whose only child is $s_f$, which are
necessarily terminal. For these, the sum over non-sink children is empty, and
the identity reduces to $F_\beta(s)=e^{-\beta E(s)}=\nu_s(s)\,e^{-\beta E(s)}$.
Since the DAG is finite, this establishes the identity for all $s\neq s_f$.
\end{proof}

\subsection{Proof of Proposition~\ref{prop:doob-representation}}
\label{app:proof_2}

\begin{proof}
For $s'\neq s_f$, dividing detailed balance at $\beta$ by detailed balance at
$0$, using the shared $P_B$, gives
$P_F^\beta(s'\mid s)/P_F^0(s'\mid s)=h_\beta(s')/h_\beta(s)$. For the sink
edge of a terminal state $s$,
$P_F^\beta(s_f\mid s)=e^{-\beta E(s)}/F_\beta(s)$ and
$P_F^0(s_f\mid s)=1/F_0(s)$, so their ratio is
$e^{-\beta E(s)}/h_\beta(s)$. This proves the second identity. Summing it
over $s'\in\operatorname{Ch}(s)$ and using
$\sum_{s'}P_F^\beta(s'\mid s)=1$ gives the first.
\end{proof}

\subsection{Proof of Proposition~\ref{prop:convex-doob-geometry}}
\label{app:proof_4}

\begin{proof}
The coefficients satisfy $c_k\ge0$ and $c_I+\sum_{j=1}^K c_j=1-c_R\le1$, and
each basis function satisfies~\eqref{eq:basis-properties}. Since $B_j(0)=0$,
\begin{equation}
  G_\theta(s,0)=0.
  \label{eq:proof4-zero}
\end{equation}
Differentiating~\eqref{eq:doob-term-basis} and using $0\le B_j'(\beta)\le1$,
\begin{equation}
  0\le\partial_\beta G_\theta(s,\beta)
  =c_I+\sum_{j=1}^K c_j B_j'(\beta)
  \le c_I+\sum_{j=1}^K c_j=1-c_R\le1.
  \label{eq:proof4-slope}
\end{equation}
Finally, since $B_j''(\beta)\ge0$,
\begin{equation}
  \partial_\beta^2 G_\theta(s,\beta)=\sum_{j=1}^K c_j B_j''(\beta)\ge0.
  \label{eq:proof4-convex}
\end{equation}
\end{proof}

A concrete basis satisfying~\eqref{eq:basis-properties} is given in
Appendix~\ref{app:convex-doob}.

\subsection{A Worked Example}
\label{app:worked-example}

Consider a tree with root $r$ and two children $u$ and $v$. The state $u$
leads to two terminal states $x_1$ and $x_2$ with utilities $U(x_1)=1$ and
$U(x_2)=0$, and $v$ leads to one terminal state $x_3$ with $U(x_3)=\tfrac12$.
On a tree, every state has a single parent, so $P_B\equiv1$ and $\nu_s$
counts the terminal states below $s$.

\paragraph{State flows and potentials.}
By Proposition~\ref{prop:laplace-representation}, with $e^{-\beta E}=e^{\beta U}$,
\begin{equation*}
  F_\beta(u)=e^{\beta}+1,\qquad F_\beta(v)=e^{\beta/2},\qquad
  F_\beta(r)=e^{\beta}+1+e^{\beta/2},
\end{equation*}
so $F_0(u)=2$ and $F_0(v)=1$, and the Doob potentials are
\begin{equation*}
  G_\beta(u)=\log\frac{e^{\beta}+1}{2},\qquad G_\beta(v)=\frac{\beta}{2}.
\end{equation*}
Both vanish at $\beta=0$ and are convex
(Corollary~\ref{cor:convex-temperature-geometry}). The potential of $v$ is
linear, since only one utility is reachable from $v$. The potential of $u$
is curved: its slope rises from the mean reachable utility, $\tfrac12$, at
$\beta=0$ to the best reachable utility, $1$, as $\beta\to\infty$, and its
intercept tends to $-\log2$, the log-fraction of reachable states that are
optimal, as in~\eqref{eq:asymptoticsa}.

\paragraph{The Doob representation.}
At $\beta=0$, the root chooses $u$ with probability
$P_F^0(u\mid r)=F_0(u)/F_0(r)=\tfrac23$ and $v$ with probability $\tfrac13$.
By Corollary~\ref{cor:successor-state-form},
\begin{equation*}
  P_F^\beta(u\mid r)
  =\frac{\tfrac23\,e^{G_\beta(u)}}{\tfrac23\,e^{G_\beta(u)}+\tfrac13\,e^{G_\beta(v)}}
  =\frac{e^{\beta}+1}{e^{\beta}+1+e^{\beta/2}},
\end{equation*}
which equals $F_\beta(u)/F_\beta(r)$, as it must. The temperature enters
only through the two successor potentials, and the reference policy
$P_F^0$ supplies the rest.

\paragraph{The Convex Doob parameterization.}
The potential of $v$ is represented exactly with initial slope
$c_I=\tfrac12$ and reserve $c_R=\tfrac12$. The potential of $u$ needs an
initial slope of $\tfrac12$ and slope increments that add the remaining
$\tfrac12$ as $\beta$ grows, which is what the basis functions provide. The
two states thus illustrate the two roles of the coefficients: the reserve
caps the slope at the best reachable utility, and the increments shape the
curvature.

\subsection{What Does Training Identify?}
\label{app:identifiability}

The softmax in~\eqref{eq:parameterized-forward-policy} has a gauge freedom:
adding the same amount to the potentials of all children of a state leaves
the forward policy unchanged. Training therefore cannot always recover the
canonical potentials themselves, only the parts of them that the policy
depends on. The following result makes this precise.

\begin{proposition}[Identification under zero TB loss]
\label{prop:identifiability}
Consider a finite rooted DAG with a normalized, strictly positive,
temperature-independent backward policy, and the parameterization
$b_\phi(s,a)+G_\theta(s_a,\beta)$ with $G_\theta(v,0)=0$. Suppose the TB
residual~\eqref{eq:conditional-tb} vanishes on every complete trajectory at
every temperature in a set $\mathcal B$ that contains $0$. Then, for every
$\beta\in\mathcal B$:
\begin{enumerate}
  \item the forward policy equals $P_F^\beta$;
  \item for any two children $c,c'$ of a common parent,
    $G_\theta(c,\beta)-G_\theta(c',\beta)=G^\star(c,\beta)-G^\star(c',\beta)$;
  \item connecting two states whenever they share a parent, the error
    $G_\theta-G^\star$ is constant on each connected component, and any
    such componentwise shift leaves the forward policy unchanged.
\end{enumerate}
\end{proposition}

\begin{proof}
Zero TB loss on every complete trajectory, with a fixed $P_B$, makes the
forward policy the unique one whose trajectory distribution matches the
tempered target together with $P_B$, which is $P_F^\beta$. At $\beta=0$,
$G_\theta$ vanishes, so $\operatorname{softmax}b_\phi=P_F^0$. At $\beta$,
the log-odds of two sibling actions are, by
Corollary~\ref{cor:successor-state-form},
$\log\bigl(P_F^0(c\mid s)/P_F^0(c'\mid s)\bigr)+G^\star(c,\beta)-G^\star(c',\beta)$
for the exact policy and
$b_\phi(s,c)-b_\phi(s,c')+G_\theta(c,\beta)-G_\theta(c',\beta)$ for the
model. Since the base terms agree, the potential differences agree, which is
item~2. Item~2 says that the error takes equal values on siblings, hence on
every connected component. Conversely, a shift that is constant on each
component changes no difference between siblings, so it leaves every
log-odds, and hence the policy, unchanged.
\end{proof}

The result separates what matters from what does not. The policy at any
temperature depends only on differences between siblings, and training pins
these down within the training range; the geometric constraints of
Section~\ref{sec:convex-doob} then govern how they continue beyond it. The
remaining shifts are harmless, and they disappear wherever a component
contains a state whose potential is known, such as a terminal state whose
potential is set in closed form, $G^\star(x,\beta)=-\beta E(x)$.

\begin{figure}[h]
  \centering
  \includegraphics[width=0.7\textwidth]{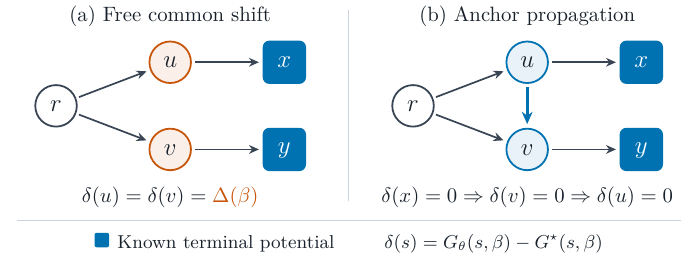}
  \caption{%
  Anchor propagation, where $\delta(s)=G_\theta(s,\beta)-G^\star(s,\beta)$
  is the error at a state under zero TB loss. (a) The root compares $u$
  and $v$, so $\delta(u)=\delta(v)$, but neither is compared with an
  anchored state, and a common shift $\Delta(\beta)$ leaves every policy
  unchanged. (b) The edge $u\to v$ makes $v$ a sibling of the anchored
  terminal state $x$, so $\delta(v)=0$, and the root then gives
  $\delta(u)=0$.
}
  \label{fig:anchor-propagation}
\end{figure}

\paragraph{Anchor propagation.}
Whether such an anchor reaches a state depends on the structure of the DAG.
In the first DAG of Figure~\ref{fig:anchor-propagation}, the root $r$ has
children $u$ and $v$, which lead to the terminal states $x$ and $y$. The root compares $u$ and $v$, which gives $\delta(u)=\delta(v)$, but $u$
and $v$ each have a single child, so this common error is not ruled out,
even with exact potentials at $x$ and $y$. The second DAG adds the edge
$u\to v$. Now $u$ compares $v$ with $x$, which anchors $v$, and the root
then anchors $u$: in the graph of item~3, the new edge puts $u$, $v$, and $x$
in one component.

\subsection{Connections to Statistical Mechanics}
\label{app:stat-mech}

Our observation that the temperature response is governed by a
temperature-invariant measure was inspired by statistical mechanics, where
the canonical partition function of a system can be written as
\begin{equation}
  Z(\beta)=\int g(E)\,e^{-\beta E}\,\mathrm dE,
\end{equation}
with $g(E)$ the density of states of the system. Changing the temperature
does not change $g$; it only reweights the energy levels through the
Boltzmann factor $e^{-\beta E}$. Proposition~\ref{prop:laplace-representation}
has the same structure, with the measure written over terminal objects
rather than over energies.

To make this precise, define for each state $s\neq s_f$ the pushforward of
$\nu_s$ under the energy map,
\begin{equation}
  g_s(A):=\nu_s\bigl(\{x\in\mathcal X: E(x)\in A\}\bigr),
  \qquad\text{that is,}\qquad
  g_s(\mathrm dE)=\sum_{x\in\mathcal X}\nu_s(x)\,\delta_{E(x)}(\mathrm dE).
\end{equation}
Proposition~\ref{prop:laplace-representation} then becomes
\begin{equation}
  F_\beta(s)=\int e^{-\beta E}\,g_s(\mathrm dE),
\end{equation}
so $F_\beta(s)$ is a \emph{local partition function} and $g_s$ a \emph{local
density of states} over the energies reachable from $s$. Like $g$, it is
fixed by the structure of the problem, namely the DAG, the energy function,
and the temperature-invariant backward policy, and does not depend on
$\beta$. It differs from the physical density of states in two ways. First,
$g$ counts microstates with equal weight, whereas $g_s$ weights each terminal
object by its backward path weight $\nu_s(x)$, so it counts weighted paths
rather than objects. Second, $g_s$ is local: there is one for every state,
restricted to the futures reachable from it.

\paragraph{Thermodynamic reading of the main results.}
Corollary~\ref{cor:convex-temperature-geometry} is the familiar statement that
the log partition function is convex in $\beta$. Its first derivative is the
negative mean energy, and its second derivative is the energy variance, which
equals $C_V(\beta)/\beta^2$ with $C_V(\beta)$ the heat capacity. At low
temperature, the canonical potential satisfies
\begin{equation}
\label{eq:asymptoticsa}
G^\star(s,\beta)=\beta\,U^\ast_s
  +\log\mu_s\bigl(\{x:U(x)=U^\ast_s\}\bigr)+o(1),
  \qquad \beta\to\infty,
\end{equation}
where $U^\ast_s$ is the highest utility reachable from $s$. This is the
standard ground-state limit of a partition function: the slope is the
negative ground-state energy, and the intercept is the logarithm of the
normalized ground-state degeneracy.

\clearpage

\section{Model Constructions}
\label{app:models}

  Both Doob GFlowNets use the successor-state parameterization
of~\eqref{eq:parameterized-forward-policy}. For a valid action
$a\in\mathcal A(s)$ at state $s$, with $\mathcal A(s)$ the actions available
at $s$, that is, the edges of $\mathcal A$ leaving $s$, and $s_a$ the successor reached by $a$,
\begin{equation}
  \ell_\theta(s,a;\beta) = b_\phi(s,a) + G_\theta(s_a,\beta),
  \qquad
  P_{F,\theta}^{\beta}(a\mid s)
  = \frac{\exp \ell_\theta(s,a;\beta)}
         {\sum_{a'\in\mathcal A(s)}\exp \ell_\theta(s,a';\beta)},
  \label{eq:flex-policy}
\end{equation}
where the base logit $b_\phi(s,a)$ does not depend on temperature. All
transitions into the same successor share its potential, while their base
logits may differ.

\paragraph{Stop actions.}
In all our environments, stopping leads to a terminal state whose only child
is the sink: in HyperGrid, a terminal copy of the current state, and in
TF-Bind-8 and QC-LDPC, the completed object, which is reached without a
competing stop action. The parameterization~\eqref{eq:flex-policy} therefore
covers stopping as an ordinary child with a learned potential. By Corollary~\ref{cor:successor-state-form}, the exact potential of such a
state is $\beta U(x)$ for the stopped object $x$, linear in $\beta$ with
slope $U(x)\in[0,1]$. It lies in the closure of the Convex Doob family: with
$c_I\to U(x)$, $c_R\to1-U(x)$, and $c_j\to0$, the potential approximates it
arbitrarily well on any bounded temperature range.

  \subsection{Flexible Doob GFlowNet}
  \label{app:flexible-doob}

The Flexible Doob GFlowNet parameterizes this potential with a linear term
and a bounded learned residual. Let $e_\theta(s)=\operatorname{Enc}_\theta(\phi(s))$
be a temperature-independent embedding of the state features $\phi(s)$. We
define
\begin{equation}
  \begin{aligned}
    t(\beta) &= \frac{\beta}{\beta+\beta_0}, \qquad \beta_0 = 12,\\
    q_\theta(s) &= \sigma\bigl(w_q^\top e_\theta(s) + c_q\bigr),\\
    r_\theta(s,t) &= \rho\tanh\bigl(f_\theta([e_\theta(s),t])\bigr), \qquad \rho = 8,
  \end{aligned}
\end{equation}
where $\sigma$ is the logistic sigmoid and $f_\theta$ is a scalar-output MLP.
The potential is
\begin{equation}
  G_{\mathrm{flex}}(s,\beta) = \beta\,q_\theta(s) + t(\beta)\,r_\theta\bigl(s,t(\beta)\bigr).
  \label{eq:flex-potential}
\end{equation}
The constants $\beta_0$ and $\rho$ are fixed and do not change with the training
upper bound.

\paragraph{Properties.}
Since $t(0)=0$, $t(\beta)\in[0,1)$, and $|r_\theta|\le \rho$,
\begin{equation}
  G_{\mathrm{flex}}(s,0) = 0,
  \qquad
  \bigl|G_{\mathrm{flex}}(s,\beta) - \beta\,q_\theta(s)\bigr| \le \rho\,t(\beta) \le \rho.
\end{equation}
Moreover, $t(\beta) = 1 - \beta_0/(\beta+\beta_0)$, and $r_\theta$ is smooth in
$t$, so for fixed parameters
\begin{equation}
  G_{\mathrm{flex}}(s,\beta) = \beta\,q_\theta(s) + r_\theta(s,1) + O(\beta^{-1}),
  \qquad \beta\to\infty.
\end{equation}
The potential is therefore asymptotically linear, with slope
$q_\theta(s)\in(0,1)$, the same range as the slope of the true potential.
At finite temperatures, however,
\begin{equation}
  \partial_\beta G_{\mathrm{flex}}(s,\beta)
  = q_\theta(s) + t'(\beta)\Bigl[r_\theta\bigl(s,t(\beta)\bigr)
    + t(\beta)\,\partial_t r_\theta\bigl(s,t(\beta)\bigr)\Bigr],
  \qquad t'(\beta) = \frac{\beta_0}{(\beta+\beta_0)^2},
\end{equation}
and nothing constrains the bracketed term. The residual can therefore make
the slope exceed $1$ or become negative, so the parameterization enforces
neither monotonicity, convexity, nor a slope bound over finite temperatures.
The linear tail also does not guarantee correct extrapolation, since the
learned slope $q_\theta(s)$ need not match the true asymptotic slope
$U^\ast_s$.

  \subsection{Convex Doob GFlowNet}
  \label{app:convex-doob}

  The implementation works with the normalized utility $U\in[0,1]$, so the
target geometry of the canonical potential is
\begin{equation}
  G(s,0)=0,\qquad 0\le\partial_\beta G(s,\beta)\le1,\qquad
  \partial_\beta^2 G(s,\beta)\ge0.
\end{equation}

\paragraph{Coefficients.}
The network maps each state to coefficients on the simplex,
\begin{equation}
  \bigl(c_I(s),c_1(s),\ldots,c_K(s),c_R(s)\bigr)
  = \operatorname{softmax}\bigl(\eta_\theta(s)\bigr),
  \qquad c_I+\sum_{j=1}^K c_j+c_R=1,\quad c_k\ge0,
\end{equation}
and the potential is
\begin{equation}
  G_{\mathrm{conv}}(s,\beta) = c_I(s)\,\beta + \sum_{j=1}^K c_j(s)\,B_j(\beta).
  \label{eq:convex-potential-app}
\end{equation}
Here $c_I$ is the initial slope, each $c_j$ is a slope increment that switches
on around a fixed temperature, and $c_R$ is unused slope budget. The
coefficient $c_R$ multiplies a zero basis function and does not enter
$G_{\mathrm{conv}}$. It is needed because not every state should reach the
maximal slope: the true asymptotic slope is the best reachable utility
$U^\ast_s$, which is below $1$ for states that cannot reach an optimal object.

\paragraph{Basis functions.}
Each basis function has a fixed center $\mu_j\ge0$ and width $\tau_j>0$,
given for each experiment in Appendix~\ref{app:basis-dictionaries}. With
$a_j=\sigma(-\mu_j/\tau_j)$ and $z_j=(\beta-\mu_j)/\tau_j$, we define the
basis through its derivative,
\begin{equation}
  B_j'(\beta) = \frac{\sigma(z_j)-a_j}{1-a_j},
\end{equation}
which increases monotonically from $B_j'(0)=0$ to $B_j'(\infty)=1$, so that
$B_j$ is a smoothed hinge whose slope switches on around $\beta=\mu_j$.
Integrating with $B_j(0)=0$ gives
\begin{equation}
  B_j(\beta) = \frac{\tau_j\bigl[\operatorname{softplus}(z_j)
    -\operatorname{softplus}(-\mu_j/\tau_j)\bigr] - a_j\,\beta}{1-a_j},
\end{equation}
and differentiating twice gives
\begin{equation}
  B_j''(\beta) = \frac{\sigma(z_j)\bigl(1-\sigma(z_j)\bigr)}{\tau_j\,(1-a_j)}\ge0.
\end{equation}
Each basis function therefore satisfies the requirements
\eqref{eq:basis-properties}. Since $\operatorname{softplus}(z)=z+o(1)$ as
$z\to\infty$, it is also asymptotically linear,
\begin{equation}
  B_j(\beta) = \beta - \kappa_j + o(1),
  \qquad
  \kappa_j = \frac{\mu_j + \tau_j\operatorname{softplus}(-\mu_j/\tau_j)}{1-a_j} > 0.
\end{equation}

\paragraph{Properties of the potential.}
By Proposition~\ref{prop:convex-doob-geometry}, $G_{\mathrm{conv}}(s,\cdot)$
is convex and nondecreasing with $G_{\mathrm{conv}}(s,0)=0$ and slope in
$[0,1]$. For this basis, the slope increases from $c_I(s)$ at $\beta=0$ to
$1-c_R(s)$ as $\beta\to\infty$, and since $B_j(\beta)=\beta-\kappa_j+o(1)$,
\begin{equation}
  G_{\mathrm{conv}}(s,\beta)
  = \bigl(1-c_R(s)\bigr)\beta - \sum_{j=1}^K c_j(s)\,\kappa_j + o(1),
  \qquad \beta\to\infty.
\end{equation}
The potential is therefore asymptotically linear with slope $1-c_R(s)$ and a
nonpositive intercept, matching the structure of the true potential, whose
low-temperature slope is $U^\ast_s\in[0,1]$ and whose intercept
$\log\mu_s\bigl(\{x:U(x)=U^\ast_s\}\bigr)$ is also nonpositive.

\paragraph{Why not a mixture of exponentials?}
Since $e^{G^\star(s,\beta)}=\mathbb E_{\mu_s}[e^{\beta U(X)}]$, a more literal
parameterization would discretize $\mu_s$ on fixed atoms $u_k\in[0,1]$,
\begin{equation*}
  G_{\mathrm{mix}}(s,\beta)=\log\sum_k w_k(s)\,e^{\beta u_k},
\end{equation*}
with weights $w(s)$ on the simplex. This form satisfies all the constraints
of~\eqref{eq:canonical-potential-properties}, but its low-temperature
behavior is fragile. With softmax weights, every $w_k$ is positive, so as
$\beta\to\infty$,
$G_{\mathrm{mix}}(s,\beta)=\beta\max_k u_k+\log w_{k^\ast}(s)+o(1)$: the
asymptotic slope is the largest atom for every state, whereas the true slope
is the best reachable utility $U^\ast_s$. A small weight on a high atom
changes the slope by $O(1)$ once $\beta$ is large enough, and the learned
weights only determine at which temperature this happens, often within the
extrapolation range. In the Convex Doob GFlowNet, the slope is instead
additive in the coefficients, so a coefficient of size $\varepsilon$ changes
it by at most $\varepsilon$, and the asymptotic slope $1-c_R(s)$ is
continuous in them. In preliminary experiments, the mixture extrapolated poorly for this reason.
Weights that can be exactly zero, as produced by
entmax~\citep{peters2019sparse}, would avoid the problem, but in our
attempts such a model did not train stably, and we leave this to future
work.

  \subsection{Temperature-Conditioned Baselines}
  \label{app:baselines}

We reimplement the Layer, Logit, and Layer + Logit GFlowNets following the
released implementation of~\citet{kim2024logits}, and train
and evaluate them in the same way as the Doob GFlowNets. The three baselines
differ only in how the inverse temperature enters the forward policy.

\paragraph{Notation.}
Let $\alpha_\theta(s,s')$ denote a temperature-independent policy logit for
the transition $s\to s'$, let $\omega_\theta(\beta)$ denote a learned
embedding of the inverse temperature, and let $T_\theta(\beta)>0$ denote a
softmax temperature predicted from $\beta$. \citet{kim2024logits} describe
standard temperature conditioning as injecting $\omega_\theta(\beta)$ into the
policy network, and propose instead to scale the policy logits directly by a
learned function of $\beta$; the two mechanisms can also be combined.

\paragraph{Layer GFlowNet.}
Layer conditioning feeds the temperature embedding into the policy network,
so the action logits may depend on $\beta$ arbitrarily:
\begin{equation}
  P_F^{\mathrm{Layer}}(s'\mid s,\beta)
  = \operatorname{softmax}_{s'}\bigl[\alpha_\theta\bigl(s,s',\omega_\theta(\beta)\bigr)\bigr].
\end{equation}

\paragraph{Logit GFlowNet.}
The Logit GFlowNet keeps the base logits independent of temperature and
learns a single positive softmax temperature:
\begin{equation}
  P_F^{\mathrm{Logit}}(s'\mid s,\beta)
  = \operatorname{softmax}_{s'}\left[\frac{\alpha_\theta(s,s')}{T_\theta(\beta)}\right].
\end{equation}
Following~\citet{kim2024logits}, $T_\theta$ is produced by a small
temperature encoder--decoder network, with a softplus output to ensure
$T_\theta(\beta)>0$. This is the global logit-scaling family of Section~\ref{sec:global-scaling}
with $\lambda(\beta)=1/T_\theta(\beta)$, so
Proposition~\ref{prop:global-scaling-limitation} applies directly;
Appendix~\ref{app:hypergrid-8d} examines its consequences empirically.

\paragraph{Layer + Logit GFlowNet.}
Since logit scaling does not depend on the policy architecture, it can be
combined with layer conditioning, as studied in the appendix
of~\citet{kim2024logits}:
\begin{equation}
  P_F^{\mathrm{Layer+Logit}}(s'\mid s,\beta)
  = \operatorname{softmax}_{s'}\left[
      \frac{\alpha_\theta\bigl(s,s',\omega_\theta(\beta)\bigr)}{T_\theta(\beta)}
    \right].
\end{equation}

Table~\ref{tab:baselines} summarizes the three forms.

\begin{table}[h]
  \centering
  \caption{Forward-policy logits of the temperature-conditioning baselines.}
  \label{tab:baselines}
  \begin{tabular}{ll}
    \toprule
    Method & Logit for $s\to s'$ \\
    \midrule
    Layer GFlowNet         & $\alpha_\theta\bigl(s,s',\omega_\theta(\beta)\bigr)$ \\
    Logit GFlowNet         & $\alpha_\theta(s,s')\,/\,T_\theta(\beta)$ \\
    Layer + Logit GFlowNet & $\alpha_\theta\bigl(s,s',\omega_\theta(\beta)\bigr)\,/\,T_\theta(\beta)$ \\
    \bottomrule
  \end{tabular}
\end{table}

\paragraph{Backward policies.}
Unlike the Doob GFlowNets, the baselines do not rely on a
temperature-independent backward policy. During selection, they may
therefore use a fixed backward policy, a learned temperature-independent
one, or a learned backward policy conditioned on $\beta$.

\subsection{Algorithms and Complexity}
\label{app:algorithms}

Algorithm~\ref{alg:doob-forward} computes the forward policy of both Doob
GFlowNets, and Algorithm~\ref{alg:doob-training} trains either one with
temperature-conditioned trajectory balance. We use the notation of
Appendix~\ref{app:models}: a valid action $a$ at state $s$ leads to the
successor $s_a$, $b_\phi(s,a)$ is the temperature-independent base logit, and
$G_\theta(s_a,\beta)$ is the successor potential. The two variants differ
only in how this potential is evaluated. All softmax operations use a
numerically stable log-sum-exp.

\begin{algorithm}[h]
  \caption{Forward policy of the Doob GFlowNets}
  \label{alg:doob-forward}
  \begin{algorithmic}[1]
    \Require state $s$, inverse temperature $\beta\ge0$, variant (Convex or
      Flexible)
    \For{$a\in\mathcal A(s)$}
      \State $e\gets e_\theta(s_a)$
        \Comment{temperature-independent successor embedding}
      \If{Convex}
        \State $(c_I,c_1,\ldots,c_K,c_R)\gets\operatorname{softmax}\bigl(\eta_\theta(e)\bigr)$
        \State $g_a\gets c_I\,\beta+\sum_{j=1}^K c_j\,B_j(\beta)$
      \Else
        \State $t\gets\beta/(\beta+\beta_0)$
                \State $g_a\gets\beta\,\sigma\bigl(w_q^\top e+c_q\bigr)
          +t\,\rho\tanh\bigl(f_\theta([e,t])\bigr)$
      \EndIf
      \State $\ell_a\gets b_\phi(s,a)+g_a$
    \EndFor
    \State \Return $\operatorname{softmax}_{a\in\mathcal A(s)}(\ell_a)$
  \end{algorithmic}
\end{algorithm}

\paragraph{Training.}
For a trajectory $\tau_i$ ending at $x_i$ and an inverse temperature
$\beta_j$, let $\Delta_{ji}$ be the residual inside the square
in~\eqref{eq:conditional-tb}, with the learned log-normalizer
$\log Z_{\beta_j}$. Algorithm~\ref{alg:doob-training} samples trajectories at
a few temperatures per update and scores every trajectory at all of them.
Successor embeddings, Convex coefficients, and base logits do not depend on
$\beta$, so they are computed once per update and reused across the
temperatures.

\begin{algorithm}[h]
  \caption{Temperature-conditioned TB training of a Doob GFlowNet}
  \label{alg:doob-training}
  \begin{algorithmic}[1]
    \Require temperature sampler $\mathcal D$, batch size $N$,
      temperatures per update $M$, number of updates $J$
    \State initialize $\theta$, $\phi$, $\log Z$, and, if learned, $\psi$
    \For{$k=1,\ldots,J$}
      \State draw $\beta_1,\ldots,\beta_M\sim\mathcal D$
      \For{$j=1,\ldots,M$}
        \State sample $N/M$ trajectories with
          Algorithm~\ref{alg:doob-forward} at $\beta_j$, with exploration
      \EndFor
      \State evaluate the reward of every sampled terminal object
      \For{$j=1,\ldots,M$}
        \State compute $\Delta_{ji}$ for all $N$ trajectories at $\beta_j$
          \Comment{reuses $\beta$-independent outputs}
      \EndFor
      \State $\mathcal L\gets(MN)^{-1}\sum_{j=1}^M\sum_{i=1}^N\Delta_{ji}^2$
      \State update $\theta$, $\phi$, $\log Z$, and any learned $\psi$ with
        $\nabla\mathcal L$
    \EndFor
  \end{algorithmic}
\end{algorithm}

\paragraph{Implementation details.}
In HyperGrid and TF-Bind-8, $N=128$ and $M=4$, and trajectories are sampled
from the mixture $0.98\,P_{F,\theta}^{\beta}+0.02\,\mathrm{Uniform}(\mathcal A(s))$.
The loss uses the model probabilities $P_{F,\theta}^{\beta}$ without
importance weighting, and evaluation uses the model policy without
exploration. The backward policy is fixed or learned from the child state
alone, and is independent of $\beta$ for both Doob variants; on graphs with
parallel edges, it is a distribution over incoming edges. QC-LDPC uses the
same potentials and cross-temperature scoring with $P_B\equiv1$.

\paragraph{Computational complexity.}
Let $A$ be the number of actions at a state, $d$ the dimension of the state
features, $h$ the hidden width, and $K$ the number of basis functions. For
networks of fixed depth, Table~\ref{tab:doob-complexity} gives the cost of
evaluating the forward policy at one state and one temperature, excluding
the reward and the backward policy. The baselines compute all action logits
from one encoding of the parent state, whereas the Doob GFlowNets encode
each successor, which multiplies the encoding cost by $A$.

\begin{table}[h]
  \centering
  \caption{Cost of evaluating the forward policy at one state, split into
  a part independent of $\beta$, computed once per state, and a part
  repeated for every temperature, for dense networks of fixed depth.}
  \label{tab:doob-complexity}
  \begin{tabular}{lll}
    \toprule
    Method & Once per state, $C_0$ & Per temperature, $C_\beta$ \\
    \midrule
    Logit GFlowNet                & $O(dh+h^2+hA)$         & $O(A)$ \\
    Layer and Layer + Logit       & $O(dh)$                & $O(h^2+hA)$ \\
    Flexible Doob GFlowNet        & $O\bigl(A(dh+h^2)\bigr)$    & $O(Ah^2)$ \\
    Convex Doob GFlowNet          & $O\bigl(A(dh+h^2+hK)\bigr)$ & $O(AK)$ \\
    \bottomrule
  \end{tabular}
\end{table}

The difference between the two Doob variants appears when the same states
are scored at $M$ temperatures. If $Q$ distinct successors are evaluated,
Convex Doob computes each coefficient vector once and forms all potentials
with a matrix product of cost $O(MQK)$, after evaluating the $K$ basis
functions at the $M$ temperatures. Flexible Doob reuses each embedding and
slope, but evaluates its temperature-conditioned residual network for every
pair of successor and temperature, at cost $O(MQh^2)$. Among the baselines,
the Logit GFlowNet reuses its temperature-independent logits, while the
Layer and Layer + Logit GFlowNets repeat their conditioned layers at every
temperature. For $N$ trajectories of length at most $T$, scored at $M$ temperatures, one
update costs
\begin{equation*}
  O\bigl(NT\,(C_0+M\,C_\beta)+NT\,C_B+N\,C_R\bigr),
\end{equation*}
where $C_B$ is the cost of the backward policy per visited state and $C_R$
the cost of one reward evaluation. A backward policy conditioned on $\beta$
replaces $NT\,C_B$ by $MNT\,C_B$. Neither the policy nor the update sums over
terminal objects. The training-time-matched comparison
(Appendix~\ref{app:compute-matched}) measures the resulting trade-off in
practice: within the same time, Convex Doob completes fewer updates than the
baselines but reaches a lower OOD error.

In QC-LDPC, the policies use graph encoders and action-wise scorers, so the
table does not apply directly. If one graph encoding costs $C_G$, the Doob
GFlowNets add $O(A\,C_G)$ per decision to encode the candidate successors,
and these encodings are reused across temperatures. Lifting and Monte Carlo
decoding enter through $C_R$.

\clearpage

\section{Experimental Setup}
\label{app:experimental-setup}

\subsection{Selection and Training}
\label{app:selection-training}

\begin{figure}[h]
  \centering
  \includegraphics[width=\textwidth]{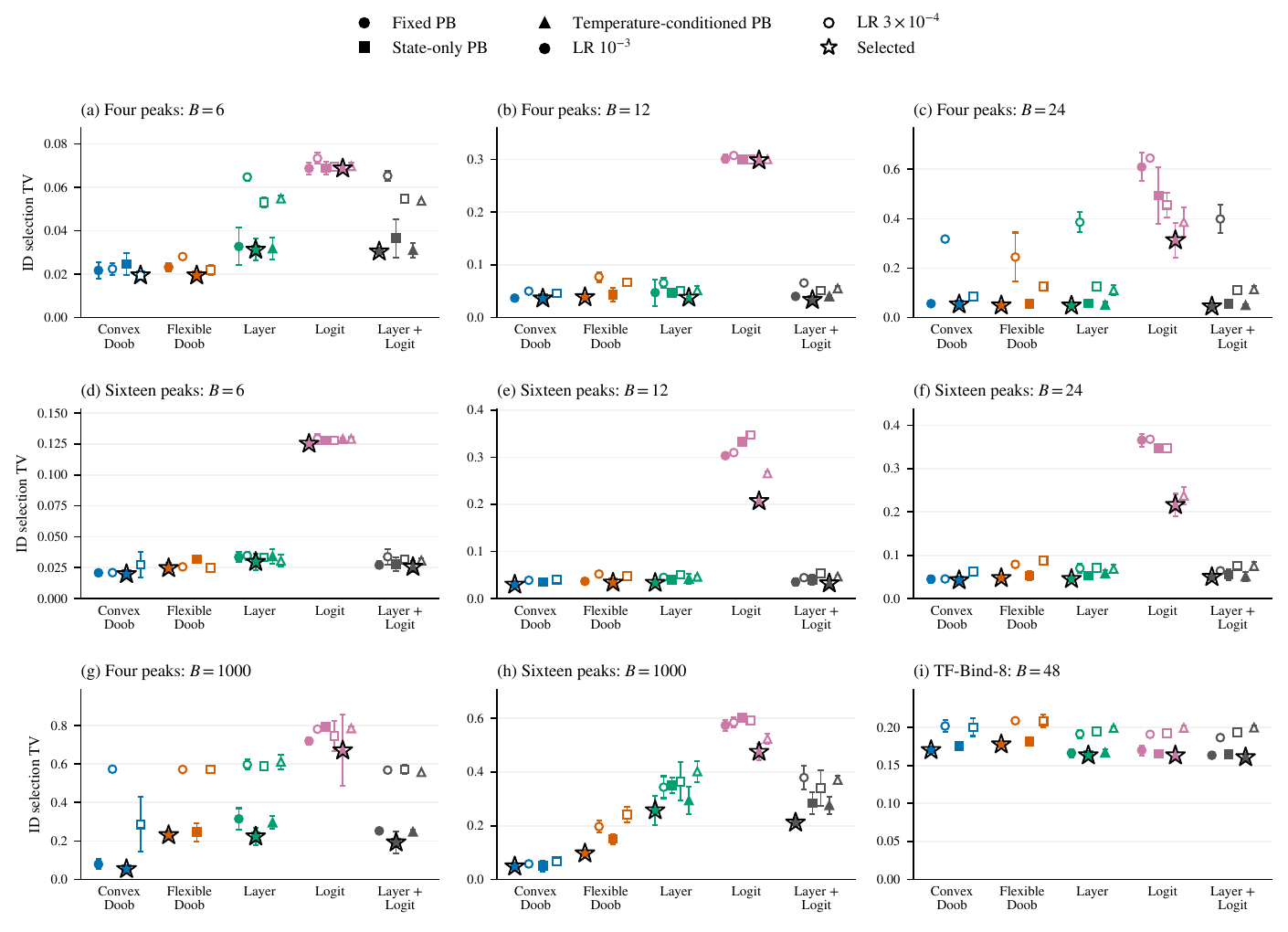}
  \caption{%
    Hyperparameter selection for all searched settings. Each marker shows
    one candidate's mean ID TV over three development seeds, with error bars
    of one sample standard deviation. Marker shape denotes the backward
    policy, fill denotes the learning rate, and stars mark the selected
    configurations (Table~\ref{tab:selected-configs}).
  }
  \label{fig:selection}
\end{figure}

\paragraph{Training.}
Unless stated otherwise, every run uses 15{,}000 updates. Each update samples
128 trajectories, 32 at each of four temperatures, and scores all 128
trajectories at all four temperatures in the TB loss. We use Adam with
$(\beta_1,\beta_2)=(0.9,0.999)$, $\epsilon=10^{-8}$, and no weight decay,
clip gradient norms at $5$ per module and $10$ globally, and evaluate the
final checkpoint.

For a training range $[0,B]$ with $B\le24$, training temperatures follow
$0.1\,\delta_0+0.9\,\mathrm{Uniform}[0,B]$. The wide range $[0,1000]$ uses
four bands with endpoints $0,24,96,384,1000$. Each update draws its four
temperatures from one band: the first band follows
$0.2\,\delta_0+0.8\,\mathrm{Uniform}[0,24]$, and the others are sampled
log-uniformly. Within shuffled blocks of 20 updates, the bands receive
$(14,2,2,2)$ updates, so that $30\%$ of the updates have $\beta>24$; Flexible
Doob on the four-peak family uses $(10,4,3,3)$, which raises this share to
$50\%$. TF-Bind-8 uses the $(10,4,3,3)$ recipe with all band
endpoints scaled by $48/1000$. These recipes are fixed before the search
below and are not part of it.

\paragraph{Backward policies.}
The fixed backward policy is uniform over the valid incoming edges of each
state. Learned backward policies mask invalid edges and are initialized to
the uniform policy. A state-only backward policy receives only the state; a
temperature-conditioned one, available only to the baselines during
selection, also receives $\beta$.

\paragraph{Selection.}
For each reward family and training range, we search the learning rate
$\{10^{-3},3\times10^{-4}\}$ and the backward policy, giving four candidates
for each Doob GFlowNet and six for each baseline. Each candidate is trained
with three development seeds and scored by
\begin{equation}
  J=\frac{1}{3\,|\mathcal B_{\mathrm{ID}}|}
    \sum_{r=1}^{3}\sum_{\beta\in\mathcal B_{\mathrm{ID}}}
    \operatorname{TV}\bigl(p^\beta_{\theta_r},p^\beta_\star\bigr),
\end{equation}
using exact terminal distributions. We select the candidate with the lowest
$J$, breaking ties within $10^{-12}$ in favor of the fixed, then the
state-only backward policy, and then learning rate $10^{-3}$. The ID grid
$\mathcal B_{\mathrm{ID}}$ is $\{0,B/6,B/3,B/2,3B/4,B\}$ for HyperGrid with
$B\in\{6,12,24\}$, $\{0,8,24,96,384,1000\}$ for $B=1000$, and
$\{0,0.5,\ldots,48\}$ for TF-Bind-8. On HyperGrid, development uses one map
per family, and the selected configuration is retrained on the four
confirmation maps of that family with five seeds each
(Appendix~\ref{app:hypergrid-maps}). On TF-Bind-8, it is retrained with three
new seeds.

Figure~\ref{fig:selection} shows the scores of all candidates, and
Table~\ref{tab:selected-configs} lists the selected configurations. The
learning rate $10^{-3}$ is selected in every case but one. The Logit
GFlowNet selects the temperature-conditioned backward policy in eight of
nine settings.

\begin{table}[h]
  \centering
  \caption{Selected backward policies for each HyperGrid training range
  (columns: four- and sixteen-peak families) and for TF-Bind-8: fixed
  uniform (F), learned state-only (S), or learned temperature-conditioned
  (T). All selected learning rates
  are $10^{-3}$, except the one marked $\dagger$, which is
  $3\times10^{-4}$.}
  \label{tab:selected-configs}
  \begin{tabular}{l*{8}{c}c}
    \toprule
    & \multicolumn{2}{c}{$B=6$} & \multicolumn{2}{c}{$B=12$}
    & \multicolumn{2}{c}{$B=24$} & \multicolumn{2}{c}{$B=1000$}
    & TF-Bind-8 \\
    \cmidrule(lr){2-3}\cmidrule(lr){4-5}\cmidrule(lr){6-7}\cmidrule(lr){8-9}
    Method & 4 & 16 & 4 & 16 & 4 & 16 & 4 & 16 & $B=48$ \\
    \midrule
    Convex Doob   & S$^\dagger$ & S & S & F & S & S & S & F & F \\
    Flexible Doob & S & F & F & S & F & F & F & F & F \\
    Layer         & S & S & T & F & F & F & S & F & S \\
    Logit         & T & F & T & T & T & T & T & T & T \\
    Layer + Logit & F & T & S & T & F & F & S & F & T \\
    \bottomrule
  \end{tabular}
\end{table}

\paragraph{Fixed-configuration experiments.}
The coverage sweep and the mechanistic ablations repeat no selection. They
use the two development maps, three paired seeds, that is, the same three
seeds for every method, learning rate $10^{-3}$, a
fixed uniform backward policy, and the training-temperature distribution above for
each $B\in\{2,4,\ldots,24\}$, with the basis dictionary unchanged across
$B$. The 8D HyperGrid, including a backward-policy ablation of the Logit
GFlowNet, and the training-time-matched comparison are described in
Appendices~\ref{app:hypergrid-8d} and~\ref{app:compute-matched}, and
QC-LDPC in Appendix~\ref{app:qcldpc}.

TF-Bind-8 and the training-time-matched comparison ran on a single NVIDIA
RTX 5080; the other experiments also used NVIDIA RTX 5000 Ada GPUs.

\subsection{Architectures and Evaluation Grids}
\label{app:architectures}

\paragraph{Networks.}
On HyperGrid and TF-Bind-8, each Doob GFlowNet encodes parent and child
states with the same encoder, an MLP with two hidden layers of width $128$
and SiLU activations. HyperGrid inputs contain the normalized coordinates,
their sine and cosine features at frequencies $1$, $2$, and $4$, and a
terminal-copy flag, which gives $29$ input features in 4D and $57$ in 8D.
TF-Bind-8 inputs contain eight zero-padded one-hot vectors over the four
nucleotides, the sequence length divided by eight, and a terminal-copy
flag, which gives $34$ input features.

The base head $b_\phi$ has one hidden layer of width $128$ and outputs one
logit per action. The Convex Doob head $\eta_\theta$ has two hidden layers
of width $128$ and $K+2$ outputs, $14$ for $K=12$. For Flexible Doob,
$q_\theta$ is an affine scalar readout of the child embedding followed by a
sigmoid, and the residual network $f_\theta$ takes the child embedding
concatenated with $t=\beta/(\beta+12)$, has two hidden layers of width
$128$, and outputs a scalar, which enters the potential as
$\rho\,t\tanh(f_\theta)$ with $\rho=8$. All these hidden layers use SiLU.

The Logit GFlowNet uses the same encoder followed by two hidden layers of
width $160$ with SiLU and a linear readout. The Layer and Layer + Logit
GFlowNets use four hidden layers of width $128$ with SiLU and concatenate a
temperature embedding to the input of every layer, including the readout.
All three baselines embed $\beta/12$ with two LeakyReLU layers of width
$32$. The Logit and Layer + Logit GFlowNets divide their logits by
$\operatorname{softplus}(g(\omega))+10^{-4}$, where $\omega$ is this
embedding and $g$ has one LeakyReLU hidden layer of width $32$.

A learned backward policy has its own child encoder, an MLP with two hidden
layers of width $128$ and SiLU, followed by one SiLU hidden layer of width
$64$ and masked logits over the parents. The temperature-conditioned
version appends $\beta/12$ to the $128$-dimensional embedding before this
head.

Each GFlowNet learns its own log-normalizer with the same architecture,
\begin{equation*}
  \log Z_\beta=z_0+h(\beta/12)-h(0),
\end{equation*}
where $h$ has two LeakyReLU hidden layers of width $64$ and a scalar linear
output. On HyperGrid and TF-Bind-8, $z_0$ is initialized to the log number
of terminal objects, the exact value at $\beta=0$, and the readout of $h$
to zero. On QC-LDPC, the initial value is fitted to reward estimates from a
separate batch of $32$ proposals.

On QC-LDPC, the GFlowNets and PPO encode the partial base matrix with a
bipartite graph encoder of width $128$: two rounds of mean aggregation,
each updating the variable nodes and then the check nodes with
type-specific affine maps and SiLU, with weights tied across the rounds.
Separate heads score the degree of the next column and the subset of check
nodes it connects to. For the Doob potentials, a child encoder with two
SiLU layers of width $128$ takes the flattened child matrix, the eight
check-node embeddings, a pooled graph embedding, and four scalars encoding
progress, decision phase, pending degree, and completion. Convex Doob uses
$48$ basis functions and a head with $50$ outputs
(Appendix~\ref{app:basis-dictionaries}).

\paragraph{Ablation variants.}
The three ablations of Section~\ref{sec:ablations} keep the dictionary and
the $14$ outputs of the coefficient head and change only how these outputs
are mapped to coefficients. Write $d=14$, $a=1/d$,
$u_i=\eta_i-d^{-1}\sum_{k=1}^{d}\eta_k$, and
$(w_1,\ldots,w_{13})=(c_I,c_1,\ldots,c_{12})$; the last output plays the
role of the reserve. For $i=1,\ldots,13$:
\begin{itemize}
  \item \emph{Unconstrained Fixed-Basis:} $w_i=a(1+u_i)$, which can take
  either sign and has no bound.
  \item \emph{Convex-Monotone Basis:}
  $w_i=\operatorname{softplus}(b+\gamma u_i)$, with $b=\log(e^a-1)$ and
  $\gamma=a/(1-e^{-a})$, which is positive with no bound on $\sum_iw_i$.
  \item \emph{Bounded-Slope Nonconvex Basis:} with $q_0=0$, $p_i=i/d$, and
  \begin{equation*}
    q_i=\sigma\!\left(\log\frac{p_i}{1-p_i}
         +\frac{\sum_{k=1}^{i}u_k}{d\,p_i(1-p_i)}\right),
  \end{equation*}
  $w_i=q_i-q_{i-1}$. The cumulative coefficients $q_i$ lie in $(0,1)$ but
  need not be ordered.
\end{itemize}
At equal outputs, each map gives the same coefficients, $w_i=a$, and the
same first derivatives as the softmax of Convex Doob, so all variants start
from the same potential. To see that the last variant bounds the slope,
let $(\psi_1,\ldots,\psi_{14})=(\beta,B_1,\ldots,B_{12},0)$. Then
$G=\sum_{i=1}^{13}q_i(\psi_i-\psi_{i+1})$, and for our dictionary the
derivatives $\psi_i'-\psi_{i+1}'$ are nonnegative and sum to one, so the
slope is a convex combination of the $q_i$ and lies in $[0,1]$, but it need
not increase with $\beta$. The nonconvex oracle of
Table~\ref{tab:basis-approx} uses the same differences and optimizes the
$q_i$ directly over $[0,1]^{13}$ for each child.

\paragraph{Evaluation grids.}
The 4D HyperGrid curves in Figures~\ref{fig:main-temperature-result}
and~\ref{fig:wide-range} use one common grid of $168$ temperatures,
restricted to the range shown: the union of $\{0,0.5,\ldots,48\}$, $65$
geometrically spaced points from $48$ to $2000$, and
$\{96,192,384,768,1000,1250,1500\}$. For training on $[0,24]$, the ID points
are $\{0,0.5,\ldots,24\}$, and the cold-ID and near-OOD summaries use
$\{12,18,24\}$ and $\{32,40,48\}$. For training on $[0,1000]$, the cold-ID
and OOD summaries use $\{96,384,1000\}$ and $\{1250,1500,2000\}$. The
coverage sweep and the ablations (Figure~\ref{fig:mechanistic-ablation})
average over the same $144$ OOD points $\{24.5,25,\ldots,96\}$ for every
training bound, and the basis experiments of
Appendix~\ref{app:basis-sensitivity} use $\{0,2,\ldots,96\}$. TF-Bind-8 is
evaluated on $\{0,0.5,\ldots,96\}\cup\{192,384\}$, and the 8D HyperGrid on
$\{0,8,24,48\}$. All averages over a grid are unweighted.

\paragraph{QC-LDPC temperatures.}
The $36$ training values of $\beta/\beta_{\mathrm{train}}$ are
\begin{equation*}
  \{i/32 : i=0,\ldots,32\}\cup\{1/128,\,1/64,\,2/3\}.
\end{equation*}
Each update draws $M=4$ of them, one uniformly from each quarter of
$[0,1]$, with interior boundaries assigned to the upper quarter and the
endpoints $0$ and $1$ excluded; on updates $1,5,9,\ldots$, the first and
last draws are replaced by $0$ and $1$. Each GFlowNet generates eight
candidate codes at each of the four temperatures and scores all $32$ at all
four, reusing the reward estimate of each code. The main evaluation uses
$\beta/\beta_{\mathrm{train}}\in\{0,1/4,1/2,1,2,4,8\}$, and the longer codes
of Appendix~\ref{app:qc-longer} use $\{1,8\}$.

  \subsection{HyperGrid Maps}
  \label{app:hypergrid-maps}

\begin{figure}[h]
  \centering
  \includegraphics[width=\textwidth]{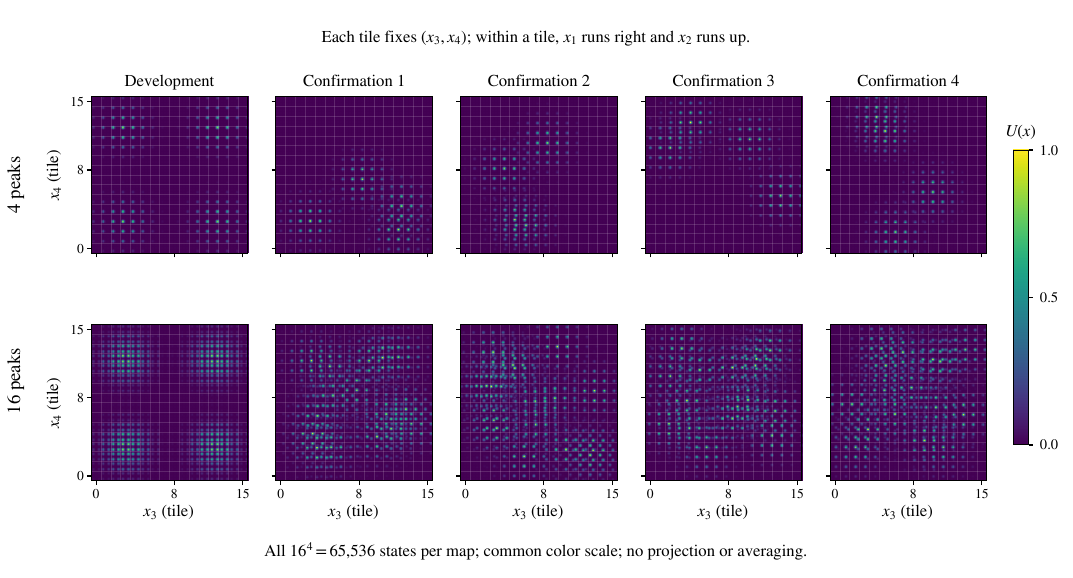}
  \caption{%
    Utility $U(x)$ of all ten HyperGrid maps. Each tile fixes $(x_3,x_4)$,
    and within a tile $x_1$ runs right and $x_2$ runs up, so every one of the
    $16^4$ states is shown without projection or averaging. Colors show
    utility, not probability at any temperature.
  }
  \label{fig:hypergrid-maps}
\end{figure}

All 4D HyperGrid experiments use the state space $x\in\{0,\ldots,15\}^4$;
the 8D HyperGrid is described in Appendix~\ref{app:hypergrid-8d}. Starting
from the origin, each action increments one coordinate or stops, and every
grid point can terminate, so each map has $16^4=65{,}536$ terminal states. A map is defined by a set of peak centers $\mathcal C$, with utility
\begin{equation}
  U_{\mathcal C}(x)=\max_{c\in\mathcal C}
  \exp\!\left(-\frac{\|x-c\|_2^2}{2\,(1.5)^2}\right)
\end{equation}
and target $p_\star^\beta(x)\propto\exp(\beta U_{\mathcal C}(x))$. The utility
is the maximum over Gaussian peaks, not their sum, so every peak has height
$1$ and width $1.5$ grid units; maps differ only in the number and location
of their peaks.

\paragraph{Development and confirmation maps.}
Each family, with four or sixteen peaks, has one development map and four
confirmation maps (Table~\ref{tab:hypergrid-maps},
Figure~\ref{fig:hypergrid-maps}). The sixteen-peak development map uses all
centers in $\{3,12\}^4$, and the four-peak development map uses the subset
\begin{equation}
  \mathcal C_4=\{(3,3,3,3),\,(3,12,3,12),\,(12,3,12,3),\,(12,12,12,12)\}.
\end{equation}
For each confirmation map, candidate centers are drawn uniformly from
$\{2,\ldots,13\}^4$ and accepted only if their Euclidean distance to every
previously accepted center is at least $5$, until four or sixteen centers
are accepted. The map seeds are fixed in advance, and all center
coordinates are provided with the code.

\begin{table}[h]
  \centering
  \caption{HyperGrid maps used in the experiments.}
  \label{tab:hypergrid-maps}
  \begin{tabular}{lll}
    \toprule
    Family & Development map & Confirmation maps (map seeds) \\
    \midrule
    Four peaks    & $\mathcal C_4$  & four maps (95201--95204) \\
    Sixteen peaks & $\{3,12\}^4$    & four maps (95205--95208) \\
    \bottomrule
  \end{tabular}
\end{table}

\paragraph{Use across experiments.}
In the main comparisons, with training ranges $[0,24]$ and $[0,1000]$,
hyperparameters are selected on the development maps, and results are
reported on the four confirmation maps of each family. Selections for
$[0,6]$ and $[0,12]$ are made in the same way, and the selected
configurations are evaluated on the confirmation maps in the comparison of
backward policies in Appendix~\ref{app:conditioned-pb}. The
confirmation maps are used only for reporting, never for selection, and the
same maps serve all four training ranges. The coverage sweep and the
mechanistic ablations use only the two development maps.

\subsection{Basis Dictionaries}
\label{app:basis-dictionaries}

The basis centers and widths are fixed before training and are not learned.
For HyperGrid and TF-Bind-8, we use $K=12$ basis functions with centers
\begin{equation*}
  (\mu_1,\ldots,\mu_{12})=(0.5,1,2,3,4,6,8,12,16,20,28,40)
\end{equation*}
and widths $\tau_j=0.5+0.25\mu_j$, in units of $\beta$. The dictionary is the
same for every training range and is not rescaled with the training upper
bound. With the linear and reserve terms, the coefficient network outputs
$14$ logits. The dictionary is a heuristic choice, fixed once before all experiments.
The tilt $e^{\beta U}$ separates two utilities that differ by $\Delta$ once
$\beta\Delta$ is of order one, so the potential bends at temperatures of
order $1/\Delta$, and the utility gaps between reachable objects span
several scales. We therefore space the centers roughly geometrically, dense
at small $\beta$ and sparse at large $\beta$, and let the widths grow with
the center, so that each basis function covers a range proportional to its
scale. Appendix~\ref{app:basis-approx} shows that this dictionary is not
the limiting factor, and Appendix~\ref{app:basis-sensitivity} shows that
the results depend little on its details.

For QC-LDPC, we use a multiscale dictionary with $K=48$. Let
$\beta_{\mathrm{train}}=\log(32768)/0.01\approx1039.72$ be the training upper
bound, and let
\begin{equation*}
  \Xi=\bigl\{0,\tfrac{1}{128},\tfrac{1}{64},\tfrac{1}{32},\tfrac{1}{16},
  \tfrac{3}{32},\tfrac18,\tfrac{3}{16},\tfrac14,\tfrac38,\tfrac12,\tfrac58,
  \tfrac34,\tfrac78,\tfrac{15}{16},1\bigr\}
\end{equation*}
be $16$ normalized center locations. At each $\xi\in\Xi$, we place three
basis functions with $r\in\{1,4,16\}$,
\begin{equation*}
  \mu_{\xi,r}=\beta_{\mathrm{train}}\,\xi,
  \qquad
  \tau_{\xi,r}=\beta_{\mathrm{train}}\,r\,
  \min\Bigl\{\max\Bigl(\frac{\xi}{8},\frac{1}{256}\Bigr),\frac{1}{32}\Bigr\},
\end{equation*}
so each center appears at three smoothing widths. With the linear and
reserve terms, the coefficient network outputs $50$ logits.

\clearpage

\section{Additional HyperGrid Results}
\label{app:hypergrid-results}
\subsection{Training-Time-Matched Comparison}
\label{app:compute-matched}

All methods are trained for 360 seconds of cumulative training time on a
single dedicated RTX 5080, on the first confirmation map of each family with
three paired seeds. The clock counts only the time spent on training updates,
excluding initialization, checkpointing, and evaluation. All methods use the
configurations selected for $\beta\in[0,24]$, without retuning for the fixed
budget, and we report the mean exact TV over the ID grid
$\{0,0.5,\ldots,24\}$ and the OOD grid $\{24.5,25,\ldots,96\}$ at checkpoints
taken every 36 seconds.

\begin{figure}[!htbp]
  \centering
  \includegraphics[width=0.8\textwidth]{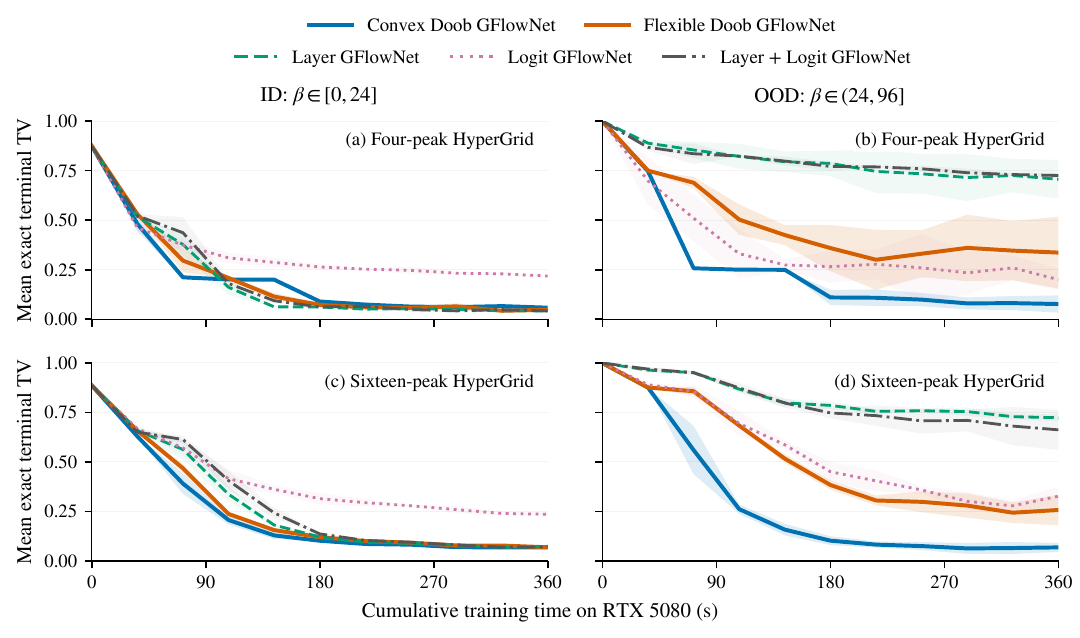}
  \caption{%
    Mean exact terminal TV over the ID grid (left) and the OOD grid (right)
    as a function of cumulative training time on a single RTX 5080, on the
    four-peak (top) and sixteen-peak (bottom) HyperGrid. Lines show means over
    three paired seeds, and bands show one standard deviation.
  }
  \label{fig:compute-matched}
\end{figure}

Within the budget, Convex Doob completes about $14{,}300$ to $14{,}700$
updates, against $16{,}700$ to $21{,}200$ for the other methods. Its mean OOD
TV first falls below $0.1$ at the 252-second checkpoint on four peaks and the
216-second checkpoint on sixteen peaks; no other method reaches $0.1$ within
the budget (Figure~\ref{fig:compute-matched}). At 360 seconds, its OOD TV is
$0.08$ and $0.07$ on the two maps, against $0.20$ to $0.34$ for the Flexible
Doob and Logit GFlowNets and $0.66$ to $0.73$ for the Layer-based
GFlowNets. In the ID regime, all methods except the Logit GFlowNet reach a
TV between $0.04$ and $0.07$.

\subsection{8D HyperGrid: A Larger State Space and the Limits of Logit Scaling}
\label{app:hypergrid-8d}

This experiment serves two purposes. It compares all methods in a state
space far larger than the 4D HyperGrid, under one fixed configuration with a
fixed backward policy. It also gives a more realistic example than
Example~\ref{ex:small-tree-expressivity} of the expressivity limitation of
global logit scaling (Proposition~\ref{prop:global-scaling-limitation}).

\paragraph{Environment.}
We use an eight-dimensional HyperGrid with coordinates in $\{0,\ldots,9\}$,
giving $10^8$ terminal objects. Starting from the origin, each action
increments one coordinate below its upper bound or stops, and policies
operate on the full coordinates. With $z=x/9$, the utility is
\begin{equation}
  U(x)=0.98\max_{j=1,\ldots,4}
  \left[h_j\exp\!\left(-\frac{\|(z-c_j)A_j\|_2^2}{2D\,w_j^2}\right)\right]
  +0.02\,z^\top b,
  \qquad D=8,
\end{equation}
with peak heights $(0.82,0.78,1,0.95)$ and widths $(0.27,0.29,0.145,0.16)$,
which give two broad, lower peaks and two narrow, higher ones. The matrices
$A_j$ couple the coordinates, and $b$ is a normalized vector of positive
weights; the map is generated from a fixed seed. As $\beta$ increases, the
target mass concentrates on the narrow high-reward peaks.

\paragraph{Training and evaluation.}
All five methods use one fixed configuration, without hyperparameter
selection: a fixed uniform backward policy, learning rate $10^{-3}$,
15{,}000 updates, and the training recipe of
Appendix~\ref{app:selection-training} with temperatures drawn from
$0.1\,\delta_0+0.9\,\mathrm{Uniform}[0,24]$, over three paired seeds. We
evaluate at $\beta\in\{0,8,24\}$ (ID) and $\beta=48$ (OOD). The target
reward distribution is computed by enumerating all $10^8$ terminal objects,
and each model's distribution from $16{,}384$ samples per seed and
temperature. Since the terminal distribution cannot be evaluated exactly for
the models, we compare reward distributions, using the TV between reward
histograms with 50 equal-width bins on $[0,1]$.

\begin{figure}[!htbp]
  \centering
  \includegraphics[width=0.9\textwidth]{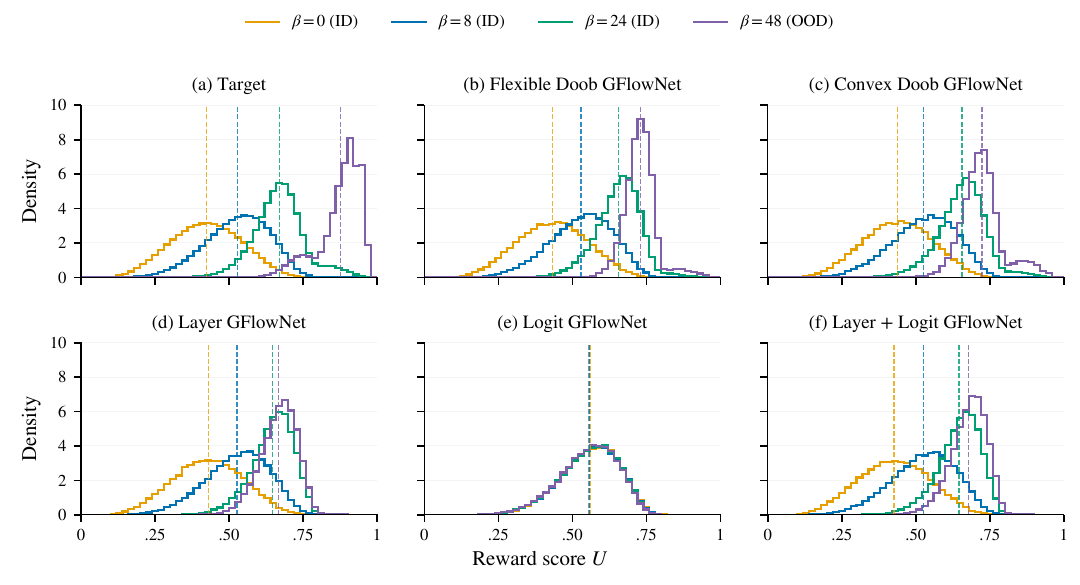}
  \caption{%
    Reward distributions on the 8D HyperGrid at three ID temperatures and
    the OOD temperature $\beta=48$. The target is computed by enumerating all
    $10^8$ terminal objects; model distributions use $16{,}384$ samples per
    seed and temperature, pooled over three seeds. Dashed lines show mean
    rewards.
  }
  \label{fig:hypergrid-8d}
\end{figure}

\paragraph{Comparison under a fixed backward policy.}
At the ID temperatures, all methods except the Logit GFlowNet closely track
the target reward distribution (Figure~\ref{fig:hypergrid-8d}), while the
Logit GFlowNet's distribution barely changes with temperature. At
$\beta=48$, both Doob GFlowNets still shift mass toward higher rewards, more
than the Layer and Layer + Logit GFlowNets, and Convex Doob has the lowest
histogram TV (Table~\ref{tab:hypergrid-8d}). Flexible Doob has a slightly
higher mean reward, so the mean and the distributional fit again differ. All
methods, however, place far less mass on the highest rewards than the target
does at $\beta=48$.

\begin{table}[!htbp]
  \centering
  \caption{Mean reward and reward-histogram TV on the 8D HyperGrid at the
  OOD temperature $\beta=48$, averaged over three seeds.}
  \label{tab:hypergrid-8d}
  \begin{tabular}{lcc}
    \toprule
    Method & Mean reward & Histogram TV \\
    \midrule
    Target                 & $0.876$ & ---     \\
    Convex Doob GFlowNet   & $0.723$ & $0.738$ \\
    Flexible Doob GFlowNet & $0.729$ & $0.793$ \\
    Layer GFlowNet         & $0.668$ & $0.860$ \\
    Logit GFlowNet         & $0.554$ & $0.926$ \\
    Layer + Logit GFlowNet & $0.679$ & $0.855$ \\
    \bottomrule
  \end{tabular}
\end{table}

\begin{figure}[!htbp]
  \centering
  \includegraphics[width=0.8\textwidth]{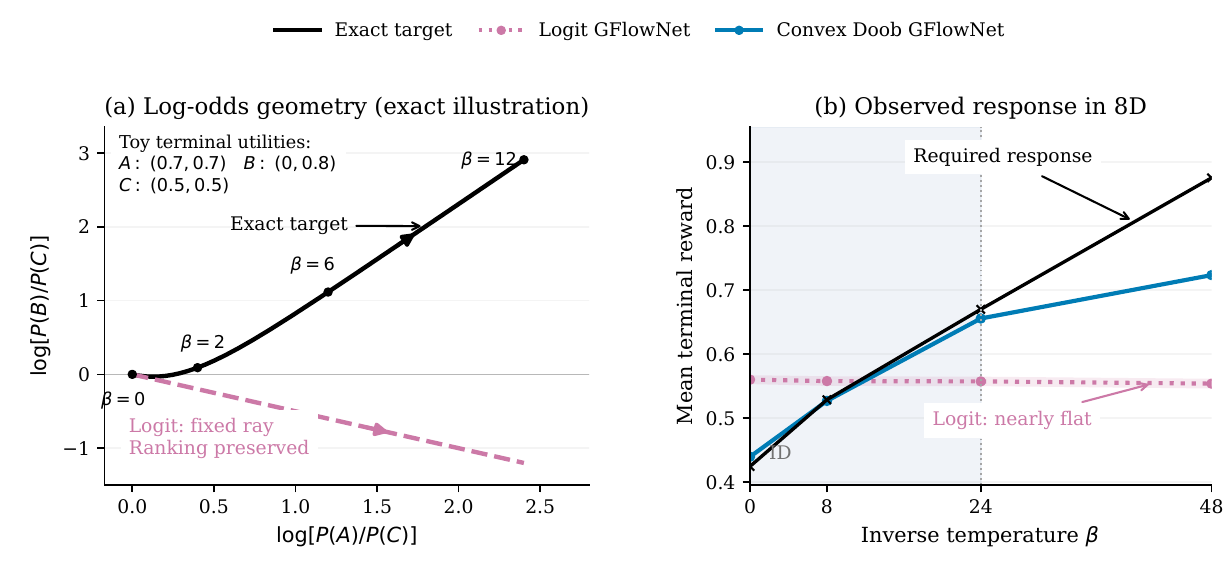}
  \caption{%
    (a) Log-odds at a state with three children, each rooting a subtree with
    two terminal objects of utilities $A\colon(0.7,0.7)$, $B\colon(0,0.8)$,
    and $C\colon(0.5,0.5)$, as $\beta$ increases. The exact target bends,
    while global logit scaling moves along a fixed ray and preserves the
    ranking of the actions; the direction of the ray is illustrative.
    (b) Mean terminal reward on the 8D HyperGrid versus $\beta$ (ID shaded)
    for the exact target, Convex Doob, and the Logit GFlowNet with a fixed
    backward policy. Lines show means over three seeds, and bands show one
    standard deviation.
  }
  \label{fig:logit-geometry}
\end{figure}

\paragraph{Why logit scaling cannot follow the target.}
With a fixed backward policy, the exact forward policy is uniquely
determined at every temperature, so the Logit GFlowNet must represent it
through global logit scaling alone. By
Proposition~\ref{prop:global-scaling-limitation}, all log-odds at a state
then move along one fixed ray as $\beta$ changes, and the ranking of the
actions never changes. The exact response generally bends away from any ray,
as the small example in Figure~\ref{fig:logit-geometry}(a) shows. In 8D, the
target mean reward rises steeply with $\beta$, and Convex Doob follows it
into the OOD range, while the Logit GFlowNet stays nearly flat
(Figure~\ref{fig:logit-geometry}(b)). Its learned softmax temperature does
change, decreasing by $16$ to $19\%$ from $\beta=0$ to $\beta=48$, yet the
mean reward stays near $0.56$. Rescaling the logits of the trained models by
up to a factor of~$16$ raises it only to $0.57$ to $0.61$, against $0.876$ for
the target at $\beta=48$, so for these learned logits, no point on the ray
comes close to the target.

\begin{figure}[!htbp]
  \centering
  \includegraphics[width=\textwidth]{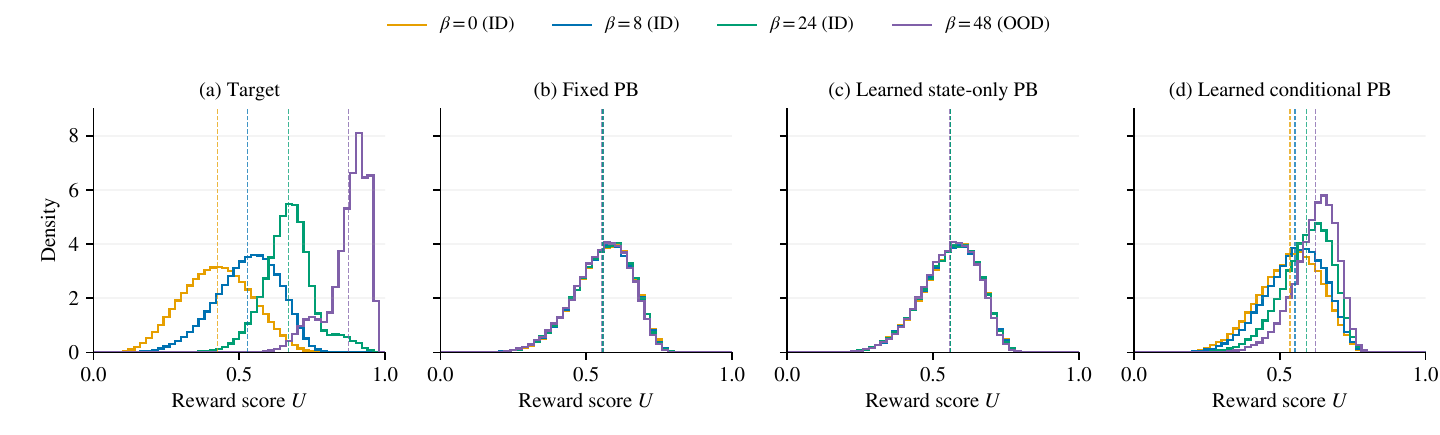}
  \caption{%
    Reward distributions of the Logit GFlowNet on the 8D HyperGrid with
    (b) a fixed backward policy, (c) a learned backward policy independent
    of $\beta$, and (d) a learned backward policy conditioned on $\beta$,
    compared with (a) the target, at three ID temperatures and $\beta=48$. In
    (b) and (c), the four curves nearly coincide. Model distributions use
    $16{,}384$ samples per seed and temperature, pooled over three seeds;
    dashed lines show mean rewards.
  }
  \label{fig:8d-logit}
\end{figure}

\paragraph{The role of the backward policy.}
To test whether a learned backward policy removes this limitation, we
retrain the Logit GFlowNet with a learned backward policy that is either
independent of $\beta$ or conditioned on it, keeping the map, forward
architecture and initialization, seeds, learning rate, and training budget
the same; the two learned backward policies also share their initialization.
Learning the backward policy without conditioning it on $\beta$ changes
nothing: its reward distributions coincide at all four temperatures, as with
the fixed backward policy (Figure~\ref{fig:8d-logit}(b, c),
Table~\ref{tab:8d-logit}). Conditioning it on $\beta$ restores part of the
response, and the distribution shifts toward higher rewards and narrows as
the temperature decreases (Figure~\ref{fig:8d-logit}(d)). A
temperature-dependent backward policy changes the flow that the forward
policy must match at each temperature, so part of the temperature dependence
moves into the backward network. The mismatch at $\beta=48$ remains large,
however, with a histogram TV of $0.899$, since the forward policy still ranks
the actions at each state the same way at every temperature.

\begin{table}[!htbp]
  \centering
  \caption{Logit GFlowNet on the 8D HyperGrid with three backward policies:
  mean reward at $\beta=0$ and $\beta=48$, and reward-histogram TV at
  $\beta=48$, averaged over three seeds.}
  \label{tab:8d-logit}
  \begin{tabular}{lccc}
    \toprule
    Backward policy & Mean reward, $\beta=0$ & Mean reward, $\beta=48$
      & Histogram TV, $\beta=48$ \\
    \midrule
    Fixed                     & $0.560$ & $0.554$ & $0.926$ \\
    Learned, independent of $\beta$ & $0.560$ & $0.557$ & $0.926$ \\
    Learned, conditioned on $\beta$ & $0.535$ & $0.622$ & $0.899$ \\
    Target                    & $0.424$ & $0.876$ & ---     \\
    \bottomrule
  \end{tabular}
\end{table}

  \subsection{Basis Approximation Versus Learned Response Error}
  \label{app:basis-approx}

The Convex Doob GFlowNet represents each potential with a fixed basis
(Appendix~\ref{app:convex-doob}). To check whether this dictionary limits
accuracy, we compare the error of trained networks with the best error the
dictionary can achieve.

\paragraph{Setup.}
We use the four-peak and sixteen-peak development maps and Convex Doob
GFlowNets trained on $\beta\in[0,12]$ with a fixed uniform backward policy,
using three paired seeds. We select a local window of states by depth and exact target visitation
probability, giving $37$ and $38$ parent states with $136$ and $142$ shared
children on the two maps. We compute the exact target action response by dynamic
programming and measure error with the centered-logit MSE
\begin{equation}
  \mathcal E=\operatorname*{mean}_{s,a,\beta}
  \Bigl(\tilde\ell_\theta(s,a;\beta)-\tilde\ell_\star(s,a;\beta)\Bigr)^2,
  \qquad
  \tilde\ell(s,a;\beta)=\ell(s,a;\beta)-\operatorname*{mean}_{a'}\ell(s,a';\beta),
\end{equation}
over $\beta\in\{0,2,\ldots,48\}$, with $\ell_\star=\log P_F^\beta$ the exact
log-policy. Centering removes the action-independent offset that the softmax
ignores. For the dictionary oracle, every child receives its own free
coefficients within the dictionary's constraints, shared across all parents
of that child, and every parent receives a free temperature-independent base;
these are fitted directly to the exact response on the same grid. Evaluated
without refitting on the finer grid $\beta\in\{0,0.5,\ldots,48\}$, the
default dictionary changes its error by less than $1\%$ on both maps, and
the three dictionaries of Table~\ref{tab:basis-variants} keep their ranking,
including on the $72$ temperatures not used for fitting.

\paragraph{Results.}
Table~\ref{tab:basis-approx} compares three levels of error. Refitting only
the temperature-independent base of the trained network roughly halves its
error, and the dictionary oracle is three orders of magnitude more accurate
than either. Table~\ref{tab:basis-variants} shows that the default
dictionary (Appendix~\ref{app:basis-dictionaries}) has a reducible residual: removing convexity or capping the basis
widths at $\tau_j=\min(0.5+0.25\mu_j,2)$ lowers the oracle error by an order
of magnitude. This residual is still far below the trained network's error, so on these
windows the dictionary's representational limit accounts for only a small
part of that error. The geometric constraints matter for
extrapolation instead: a bounded-slope nonconvex dictionary fits the exact
response better than the convex one when supervised directly, while the
corresponding variant extrapolates worse when trained without OOD
supervision (Section~\ref{sec:ablations}).

\begin{table}[!htbp]
  \centering
  \caption{Centered-logit MSE on the selected windows. Network rows show the
  mean and sample standard deviation over three seeds; the oracle is fitted
  once per map.}
  \label{tab:basis-approx}
  \begin{tabular}{lcc}
    \toprule
    & Four peaks & Sixteen peaks \\
    \midrule
    Trained Convex Doob GFlowNet      & $2.683\pm0.247$ & $2.410\pm0.361$ \\
    Network coefficients, refit base  & $1.449\pm0.106$ & $1.204\pm0.182$ \\
    Dictionary oracle                 & $0.00165$       & $0.00121$       \\
    \bottomrule
  \end{tabular}
\end{table}

\begin{table}[!htbp]
  \centering
  \caption{Numerical bounds on the minimum centered-logit MSE
  ($\times 10^{-3}$) for each dictionary on the selected windows.
  A feasible fit gives the upper bound. The Frank--Wolfe gap and
  a roundoff allowance give the lower bound.}
  \label{tab:basis-variants}
  \begin{tabular}{lcc}
    \toprule
    Dictionary & Four peaks & Sixteen peaks \\
    \midrule
    Default convex             & $[1.6447,\,1.6453]$ & $[1.2067,\,1.2075]$ \\
    Bounded-slope nonconvex    & $[0.1404,\,0.1408]$ & $[0.0274,\,0.0277]$ \\
    Convex, capped widths      & $[0.1617,\,0.1625]$ & $[0.0748,\,0.0760]$ \\
    \bottomrule
  \end{tabular}
\end{table}

\subsection{Sensitivity to the Basis}
\label{app:basis-sensitivity}

Appendix~\ref{app:basis-approx} shows that the dictionary can represent the
exact response far more accurately than training achieves. Here we test
whether the choice of dictionary affects the trained models.

\paragraph{Setup.}
We train Convex Doob GFlowNets on $\beta\in[0,24]$ on the four-peak and
sixteen-peak development maps, for $15{,}000$ updates with a fixed uniform
backward policy and learning rate $10^{-3}$, using three paired seeds. We
evaluate the final checkpoint, with no selection on OOD temperatures, and
report the mean exact terminal TV within the training range, just beyond it
($\beta\in(24,48]$), and far beyond it ($\beta\in(48,96]$, evaluated at
$\beta=50,52,\ldots,96$).

\begin{figure}[!htbp]
  \centering
  \includegraphics[width=0.6\textwidth]{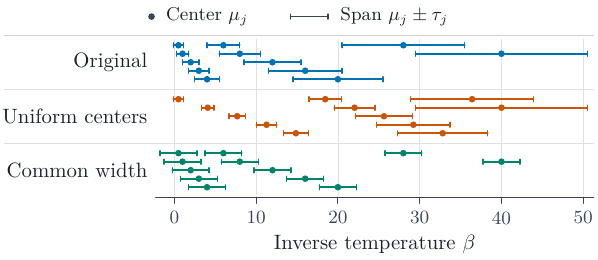}
  \caption{%
    Basis dictionaries with $K=12$: dots mark the centers $\mu_j$ and
    segments span $\mu_j\pm\tau_j$.
  }
  \label{fig:basis-dictionaries}
\end{figure}

\paragraph{Placement and width.}
Keeping $K=12$, we change either the centers or the widths of the default
dictionary (Figure~\ref{fig:basis-dictionaries}). With uniform centers,
the twelve centers are equally spaced from $0.5$ to $40$, and each keeps the
default width of the same index. With a common width, the default centers
all receive the width $\tau_j=2.25$. Within the training range and just
beyond it, all three dictionaries reach TVs between $0.02$ and $0.055$, with
differences comparable to the variation across seeds. Far beyond the range,
both alternatives are as accurate as the default or slightly more so
(Table~\ref{tab:basis-sensitivity}).

\begin{table}[!htbp]
  \centering
  \caption{Mean exact terminal TV for $\beta\in(48,96]$ of Convex Doob
  GFlowNets trained on $[0,24]$ with three dictionaries of $K=12$ basis
  functions (mean $\pm$ one standard deviation over three seeds).}
  \label{tab:basis-sensitivity}
  \begin{tabular}{lcc}
    \toprule
    Dictionary & Four peaks & Sixteen peaks \\
    \midrule
    Default         & $0.056\pm0.014$ & $0.049\pm0.032$ \\
    Uniform centers & $0.050\pm0.017$ & $0.025\pm0.015$ \\
    Common width    & $0.049\pm0.025$ & $0.026\pm0.009$ \\
    \bottomrule
  \end{tabular}
\end{table}

\begin{figure}[!htbp]
  \centering
  \includegraphics[width=\textwidth]{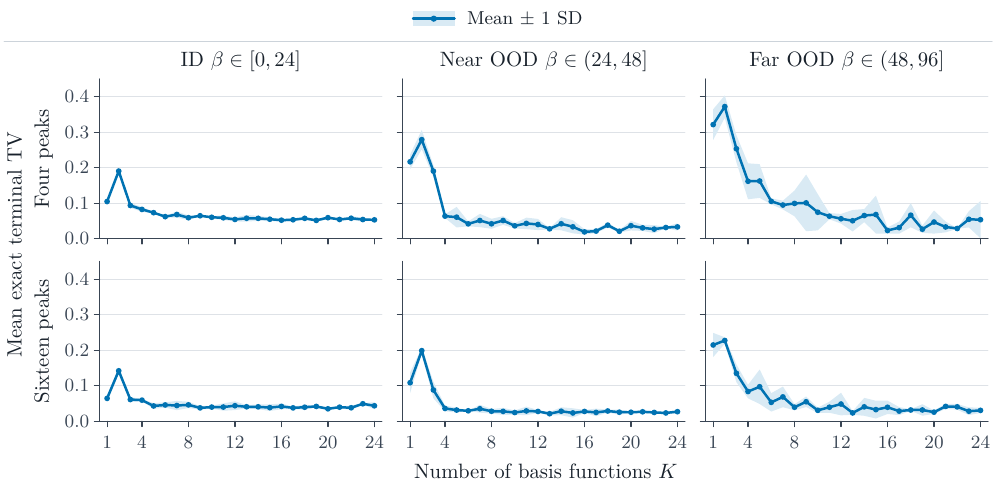}
  \caption{%
    Sensitivity to the number of basis functions $K$: mean exact terminal TV
    within the training range $[0,24]$, just beyond it, and far beyond it, on
    the four-peak (top) and sixteen-peak (bottom) development maps. Lines and
    bands show the mean and one standard deviation over three seeds.
  }
  \label{fig:basis-number}
\end{figure}

\paragraph{Number of basis functions.}
We vary $K$ from $1$ to $24$ (Figure~\ref{fig:basis-number}). For $K=1$, we
use a single center at $\mu=7$. For $K\ge2$, we interpolate the twelve
default centers linearly at $K$ equally spaced positions along their
index, including both endpoints, with widths $\tau_j=0.5+0.25\mu_j$. Within the training
range and just beyond it, most of the improvement occurs by $K=4$, with TVs of $0.082$ and $0.060$ within the range and
$0.064$ and $0.036$ just beyond it, on four and sixteen peaks. More basis
functions mainly help far beyond the range, where the TV falls from
$0.321\pm0.043$ and $0.215\pm0.034$ at $K=1$, and $0.162$ and $0.084$ at
$K=4$, to about $0.05$ and $0.03$ from $K=12$ on. The dependence on $K$ is
not monotone at very small $K$: $K=2$ is worse than $K=1$. Changing $K$ also
changes the size and initialization of the coefficient head, and the
dictionaries for different $K$ are not nested, so neighboring values of $K$
should not be compared too finely. Beyond $K=12$, the changes are small and not
monotone, and our default, $K=12$, lies in this range.

\subsection{Where Does the Extrapolation Error Come From?}
\label{app:slope-diagnostics}

The canonical potential satisfies the geometric constraints of
Section~\ref{sec:convex-doob}, but these constraints alone do not
guarantee accurate extrapolation. Here we locate the
remaining error, using exact quantities on the training-coverage experiment of
Section~\ref{sec:ablations}: two maps, $12$ training bounds, the two Doob
GFlowNets and three ablations, and three seeds, $360$ models in all.

\paragraph{Slope error.}
By Proposition~\ref{prop:identifiability}, the policy depends only on
differences between the potentials of sibling states, so we compare slopes
after removing their common shift. For a state $s$ and action $a$, let
\begin{equation*}
  \tilde G(s,a,\beta)=G(s_a,\beta)
    -\sum_{a'\in\mathcal A(s)}\pi^\star(a'\mid s)\,G(s_{a'},\beta),
\end{equation*}
including the stop action, where $\pi^\star=P_F^{24}$ is the exact policy
at the end of the training range and $d^\star(s)$ the probability of
visiting $s$ under it, normalized over decision states. These weights are
the same for every model and every training bound; only the derivatives
are taken at $\beta=96$. The slope error at $\beta$ is
\begin{equation*}
  E_\beta=\Bigl(\sum_s d^\star(s)\sum_a\pi^\star(a\mid s)
    \bigl(\partial_\beta\tilde G_\theta(s,a,\beta)
         -\partial_\beta\tilde G^\star(s,a,\beta)\bigr)^2\Bigr)^{1/2},
\end{equation*}
and we report $E_{96}$.

\paragraph{Replacing the response beyond the training range.}
As a diagnostic, we keep each trained model unchanged up to $\beta=B$ and,
beyond $B$, replace the increment of each centered potential,
$\tilde G_\theta(s,a,\beta)-\tilde G_\theta(s,a,B)$, by the exact one. In
partial versions, we replace only its asymptotic linear part or only the
nonlinear remainder. This uses the exact response, so it is a diagnostic,
not a method.

\paragraph{Results.}
Table~\ref{tab:slope-diagnostics} shows the results on sixteen peaks with
$B=24$. Slope error and TV rank the variants almost identically. With the
full exact response, every variant reaches a TV between $0.019$ and $0.027$;
across all $360$ models, the replacement improves the TV at $\beta=96$ in
$359$, with a median reduction of $0.518$. The error at $\beta=96$ is thus
almost entirely due to the learned response beyond the training range. For
Flexible Doob and the three ablations, replacing only the linear part
removes most of it, so the asymptotic slope is its main source; for Convex
Doob, whose error is small to begin with, the two partial replacements help
about equally. The two parts do not act additively: for the Bounded-Slope
Nonconvex Basis, replacing only the nonlinear remainder increases the TV.

\begin{table}[!htbp]
  \centering
  \caption{Slope error $E_{96}$ and exact terminal TV at $\beta=96$ on the
  sixteen-peak map with training range $[0,24]$, before and after replacing
  the response beyond $\beta=24$ with the exact one, in full or in part
  (means over three seeds).}
  \label{tab:slope-diagnostics}
  \begin{tabular}{lccccc}
    \toprule
    & & & \multicolumn{3}{c}{TV with exact response beyond $B$} \\
    \cmidrule(lr){4-6}
    Method & $E_{96}$ ($\times10^{-3}$) & TV & Linear part & Nonlinear part & Both \\
    \midrule
    Convex Doob                     & $4.8$  & $0.035$ & $0.025$ & $0.023$ & $0.020$ \\
    Unconstrained Fixed-Basis       & $6.2$  & $0.161$ & $0.028$ & $0.133$ & $0.021$ \\
    Bounded-Slope Nonconvex Basis   & $11.1$ & $0.467$ & $0.103$ & $0.523$ & $0.019$ \\
    Flexible Doob                   & $14.7$ & $0.460$ & $0.179$ & $0.498$ & $0.025$ \\
    Convex-Monotone Basis           & $16.4$ & $0.937$ & $0.084$ & $0.937$ & $0.027$ \\
    \bottomrule
  \end{tabular}
\end{table}

\begin{table}[!htbp]
  \centering
  \caption{Slope error $E_{96}$ and mean far-OOD TV over
  $\beta\in\{48.5,49,\ldots,96\}$ of Convex Doob versus the training bound
  $B$ (means over three seeds).}
  \label{tab:slope-by-bound}
  \begin{tabular}{rcccc}
    \toprule
    & \multicolumn{2}{c}{Four peaks} & \multicolumn{2}{c}{Sixteen peaks} \\
    \cmidrule(lr){2-3}\cmidrule(lr){4-5}
    $B$ & $E_{96}$ ($\times10^{-3}$) & TV & $E_{96}$ ($\times10^{-3}$) & TV \\
    \midrule
     2 & $9.8$  & $1.000$ & $14.9$ & $0.999$ \\
     4 & $9.8$  & $0.982$ & $9.7$  & $0.958$ \\
     6 & $14.3$ & $0.525$ & $16.9$ & $0.434$ \\
     8 & $26.4$ & $0.413$ & $23.5$ & $0.345$ \\
    10 & $33.3$ & $0.332$ & $8.5$  & $0.204$ \\
    12 & $18.3$ & $0.230$ & $13.1$ & $0.148$ \\
    14 & $11.5$ & $0.100$ & $7.3$  & $0.097$ \\
    16 & $7.5$  & $0.066$ & $5.5$  & $0.093$ \\
    18 & $5.8$  & $0.090$ & $5.8$  & $0.095$ \\
    20 & $5.4$  & $0.054$ & $6.0$  & $0.097$ \\
    22 & $5.2$  & $0.077$ & $5.5$  & $0.067$ \\
    24 & $5.3$  & $0.059$ & $4.8$  & $0.032$ \\
    \bottomrule
  \end{tabular}
\end{table}

\paragraph{The reliable range.}
Slope errors explain why some variants extrapolate better than others, but
they do not by themselves tell from which training range on extrapolation
becomes reliable. For Convex Doob, the far-OOD TV drops sharply from $B=4$
to $B=6$ on both maps and stays below $0.1$ from $B=14$ on, yet the slope
error does not decrease at this transition
(Table~\ref{tab:slope-by-bound}). A slope error computed at the edge of the
training range, with both the derivatives and the weights taken at
$\beta=B$, is only weakly to moderately associated with the far-OOD TV
across the twelve training bounds (Spearman correlations $0.27$ and $0.55$
between the three-seed means on four and sixteen peaks). In our
experiments, the reliable range is therefore set by training coverage.

\clearpage

\section{TF-Bind-8 Experiments}
\label{app:tfbind8}

\begin{figure}[h]
  \centering
  \includegraphics[width=0.7\textwidth]{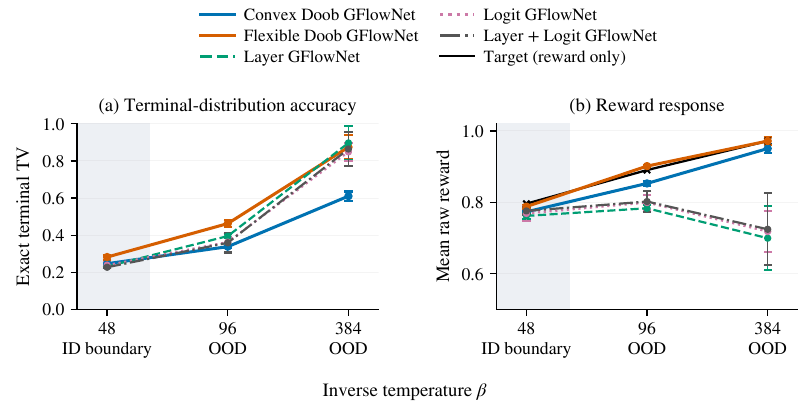}
  \caption{%
    Exact terminal TV (left) and exact mean reward $r(x)$ (right) on
    TF-Bind-8 for models trained on $\beta\in[0,48]$; the shaded point is the
    ID boundary $\beta=48$. Points show means over three seeds, with TV
    computed per seed before averaging, and error bars show one sample
    standard deviation.
  }
  \label{fig:tfbind8-accuracy}
\end{figure}

\paragraph{Setup.}
TF-Bind-8~\citep{trabucco2022designbench} contains all $4^8=65{,}536$ DNA sequences
of length eight. Starting from the empty string, each action prepends or
appends one nucleotide, and a forced stop action ends the trajectory at
length eight. Since prepending and appending the same nucleotide can produce
the same string, the graph has parallel edges; the theoretical results hold
with sums taken over edges instead of over child states. From the
binding-affinity score $r(x)\in[0,1]$, we define the utility
\begin{equation}
  U(x)=\frac{\log\bigl(\max\{r(x),10^{-3}\}/10^{-3}\bigr)}{\log 1000}\in[0,1],
\end{equation}
with target $p_\star^\beta(x)\propto\exp(\beta U(x))$. Models are trained on
$\beta\in[0,48]$, with temperatures drawn from four bands as for
HyperGrid on $[0,1000]$ (Appendix~\ref{app:selection-training}), rescaled to this range. Each model receives
15{,}000 TB updates with 128 trajectories per update, and we evaluate at the
training boundary $\beta=48$ and at the OOD temperatures $\beta=96$ and
$\beta=384$.

\begin{figure}[h]
  \centering
  \includegraphics[width=\textwidth]{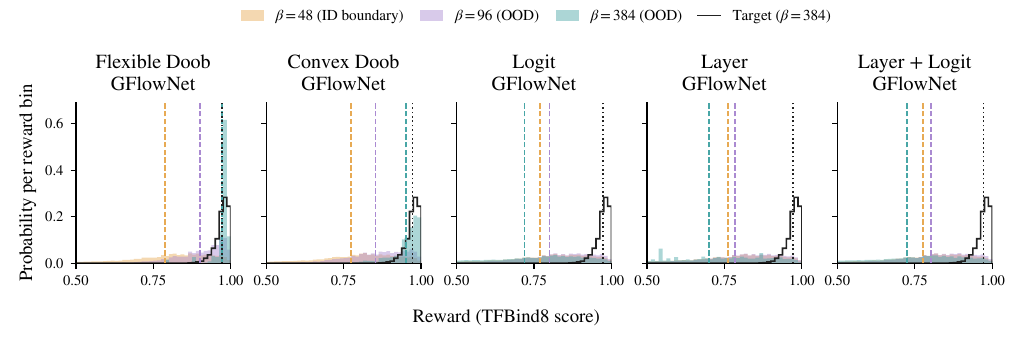}
  \caption{%
    Reward distributions on TF-Bind-8, computed from exact terminal
    probabilities in 80 equal-width bins of $r(x)$ and pooled equally over
    three seeds. Dashed lines show mean rewards; the black outline and dotted
    line show the target distribution and mean at $\beta=384$. The plot shows
    $r\in[0.5,1]$ without renormalization.
  }
  \label{fig:tfbind8-distributions}
\end{figure}

\paragraph{Selection and evaluation.}
We select the learning rate from $\{10^{-3},3\times10^{-4}\}$ and the backward
policy as in the main HyperGrid comparison, with the baselines additionally
allowed a temperature-conditioned backward policy. Each candidate is trained
with three development seeds and selected by its exact TV averaged over the
ID grid $\{0,0.5,\ldots,48\}$; the selected configuration is retrained with
three new seeds, and we evaluate the final checkpoint. TV, mean reward, and
terminal entropy are computed exactly from the full terminal distribution.

\paragraph{Results.}
No method fits the target accurately even at the ID boundary, where the TV
ranges from $0.23$ to $0.28$ (Table~\ref{tab:tfbind8},
Figure~\ref{fig:tfbind8-accuracy}). This error carries over beyond the
training range, so the comparison there is relative. The TV of every method
grows, and that of Convex Doob grows the least, to $0.34$ at $\beta=96$ and
$0.61$ at $\beta=384$, against $0.36$ to $0.46$ and $0.85$ to $0.90$ for the
other methods. Flexible Doob matches the
target mean reward at $\beta=384$ ($0.972$) but has a TV of $0.87$, because
its terminal entropy of $2.49$ is far below the target's $5.98$: it
concentrates its mass on a small number of high-reward sequences.
Figure~\ref{fig:tfbind8-distributions} shows the same effect in reward
space. Convex Doob is less concentrated, with entropy $5.62$, and its mean
reward of $0.951$ is slightly below the target. The other methods keep
entropies above the target's and mean rewards between $0.70$ and $0.72$.

\begin{table}[h]
  \centering
  \caption{TF-Bind-8 results over three seeds: exact terminal TV at the ID
  boundary and the two OOD temperatures, and exact mean reward and terminal entropy (in nats) at $\beta=384$.}
  \label{tab:tfbind8}
  \begin{tabular}{lccccc}
    \toprule
    & \multicolumn{3}{c}{TV} & \multicolumn{2}{c}{$\beta=384$} \\
    \cmidrule(lr){2-4}\cmidrule(lr){5-6}
    Method & $\beta=48$ & $\beta=96$ & $\beta=384$ & Mean reward & Entropy \\
    \midrule
    Target                 & ---   & ---   & ---   & 0.972 & 5.98 \\
    Convex Doob GFlowNet   & 0.246 & \textbf{0.338} & \textbf{0.610} & 0.951 & 5.62 \\
    Flexible Doob GFlowNet & 0.282 & 0.462 & 0.874 & 0.972 & 2.49 \\
    Layer GFlowNet         & 0.231 & 0.395 & 0.897 & 0.699 & 7.43 \\
    Logit GFlowNet         & 0.238 & 0.363 & 0.848 & 0.718 & 9.98 \\
    Layer + Logit GFlowNet & \textbf{0.227} & 0.359 & 0.864 & 0.724 & 9.33 \\
    \bottomrule
  \end{tabular}
\end{table}

We obtain TF-Bind-8 through Design-Bench~\citep{trabucco2022designbench},
whose software is released under the MIT license.

\clearpage

\section{QC-LDPC Code Generation}
\label{app:qcldpc}

\subsection{Background on LDPC Codes}
\label{app:ldpc-background}

\paragraph{Linear codes and parity checks.}
A binary linear code of length $n$ and dimension $k$ is the set of
$2^k$ codewords $c\in\{0,1\}^n$ that satisfy $Hc=0$ over
$\mathrm{GF}(2)$, where $H$ is a parity-check matrix with $n-k$
independent rows. Each row is one parity check: the bits at which the row
has a one must sum to an even number. A message of $k$ bits is mapped to
one of the codewords, and the rate $k/n$ is the share of transmitted bits
that carry information; our codes have rate $1/2$.

\paragraph{Tanner graphs and decoding.}
The matrix $H$ is the adjacency matrix of a bipartite Tanner graph, with
one variable node for each bit, one check node for each row, and an edge
wherever $H$ has a one. The degree of a variable node is the number of
checks it takes part in. LDPC codes have a sparse $H$ and are decoded by
belief propagation: each variable node sends its current belief about its
bit to its checks, each check replies with what the other bits in the
check imply about that bit, and after a fixed number of iterations each bit
is decided from its combined belief. Normalized min-sum, which we use, is a
low-cost approximation of these updates. Belief propagation is exact on a
graph without cycles; on a graph with short cycles, a node's own earlier
messages return to it and are counted again, which degrades decoding. The
shortest cycle length (the girth) and the distribution of node degrees
therefore strongly affect the error rate, especially for short codes
decoded with few iterations, as required by low-latency communication. We
measure quality by the block error rate (BLER), the fraction of transmitted
codewords that are decoded incorrectly.

\paragraph{Protographs and quasi-cyclic lifting.}
A base matrix $B\in\{0,1\}^{m_b\times n_b}$ describes a small graph, the
protograph. Lifting by a factor $Z$ replaces each one of $B$ by a
$Z\times Z$ circulant permutation matrix, an identity matrix whose columns
are cyclically shifted by some amount, and each zero by a $Z\times Z$ zero
matrix, which gives an $m_bZ\times n_bZ$ parity-check matrix. The lifted
graph keeps the node degrees of the protograph, and the shifts determine
its cycles. This construction is used in standardized codes, for example
in 5G New Radio~\citep{richardson2018design}, because the circulant
structure allows efficient encoding and decoding in hardware. Our
$8\times16$ base matrices with $Z=4$ give $32\times64$ parity-check
matrices.

\paragraph{Channels.}
On a Rayleigh fading channel, each transmitted symbol is multiplied by a
random amplitude before noise is added, which models the fluctuating signal
strength of wireless links; the AWGN channel is the special case without
fading. The ratio $E_b/N_0$ measures the signal energy per information bit
relative to the noise level.

\subsection{Summary of the Code Experiments}
\label{app:qcldpc-summary}

Table~\ref{tab:qcldpc-summary} summarizes all code experiments. Unless
stated otherwise, codes have length $64$ and rate $1/2$, the channel is
Rayleigh fading at $E_b/N_0=5.5$\,dB, and temperatures are given relative
to the end of the training range, so that $1\times$ and $8\times$ denote
$\beta/\beta_{\mathrm{train}}=1$ and $8$.

\begin{table}[!htbp]
  \centering
  \small
  \caption{Summary of the QC-LDPC experiments. BLER values are for the
  selected code unless stated otherwise (lower is better); entropy is the
  degree-composition entropy in bits (higher is more diverse).}
  \label{tab:qcldpc-summary}
  \renewcommand{\arraystretch}{1.25}
  \begin{tabularx}{\textwidth}{>{\raggedright\arraybackslash}p{2.6cm}
                               >{\raggedright\arraybackslash}p{3.4cm}
                               >{\raggedright\arraybackslash}X
                               >{\raggedright\arraybackslash}p{1.5cm}}
    \toprule
    Experiment & Setting & Main result & Details \\
    \midrule
    Main comparison
      & Five GFlowNets, PPO, GA, and PEG; three seeds
      & Convex Doob reaches a BLER of $0.117$ at $1\times$ and $0.115$ at
        $8\times$, against $0.118$ for PEG, $0.111$ for PPO, and $0.109$ for
        GA. At $8\times$, its entropy is $3.97$, against $3.55$ for PPO and
        $2.87$ for GA. The Doob and Layer GFlowNets stay valid at every
        temperature; the Logit and Layer + Logit GFlowNets often produce no
        valid code at low temperatures.
      & Fig.~\ref{fig:qcldpc-rayleigh}, App.~\ref{app:qc-selection} \\
    Diversity at matched quality
      & Proposals with BLER in $[0.115,0.120)$; Convex Doob, PPO, GA
      & Convex Doob has an entropy of $2.96$ at $1\times$ and $2.92$ at
        $8\times$, against $2.79$ for PPO and $2.61$ for GA. The
        Weisfeiler--Lehman score shows no consistent difference.
      & App.~\ref{app:qc-diversity} \\
    Channel mismatch
      & Position-dependent fading of strength $\lambda\le0.9$; codes
        reselected, without retraining, from the libraries of the main comparison
      & At $\lambda=0.9$, Convex Doob is below PPO by $0.37$ ($1\times$) and
        $0.30$ ($8\times$) percentage points; GA is best at every
        $\lambda$.
      & Fig.~\ref{fig:qcldpc-rayleigh}(d), App.~\ref{app:qc-mismatch} \\
    Several code rates
      & One Convex Doob model for rates $1/3$, $1/2$, $2/3$; three seeds
      & At every rate, the BLER decreases within the training range and stays
        at or below its training-boundary level up to $8\times$. A library
        of $64$ base matrices takes $0.4$--$0.8$\,s to generate.
      & Fig.~\ref{fig:qcldpc-crossrate}, App.~\ref{app:qcldpc-rates} \\
    AWGN channel
      & $E_b/N_0=4$\,dB; all methods; three seeds
      & Convex Doob reaches $0.01417$ at $1\times$ and $0.01413$ at
        $8\times$, against $0.01357$ for GA. PPO reaches $0.0124$ and
        $0.0120$ in two seeds and no valid code in the third.
      & Fig.~\ref{fig:qcldpc-awgn}, App.~\ref{app:qc-awgn} \\
    Larger base matrix
      & $12\times24$, lifting factor $8$, length $192$; three seeds
      & Convex Doob reaches $0.0751$ at $8\times$, against $0.0650$ for PPO and
        $0.0647$ for GA, with an entropy of $4.30$, against $2.18$ and $2.59$.
        The mean BLER of its proposals decreases from $1\times$ to $8\times$ in
        every seed.
      & Tab.~\ref{tab:qc-longer}, App.~\ref{app:qc-longer} \\
    Longer lifting
      & $8\times16$, lifting factor $16$, length $256$; three seeds
      & Convex Doob reaches $0.0629$ at $8\times$, against $0.0535$ for PPO and
        $0.0516$ for GA, with an entropy of $3.66$, against $1.18$ and $1.57$.
      & Tab.~\ref{tab:qc-longer}, App.~\ref{app:qc-longer} \\
    Lifting and simulation noise
      & Random or stable lifting, $16{,}384$ or $65{,}536$ frames; Convex
        Doob and Layer; single seed each
      & At $8\times$, Convex Doob reaches $0.1135$--$0.1148$ in all four
        configurations, against $0.1286$--$0.1408$ for Layer.
      & App.~\ref{app:qc-controls} \\
    Cost
      & All methods, main comparison
      & Each method receives $160{,}000$ candidate codes, and the realized
        simulation is nearly identical ($2.56$--$2.61$ billion frames).
        Runtimes range from $3.2$\,h (GA) to $5.9$\,h (Convex Doob).
      & App.~\ref{app:qc-cost} \\
    \bottomrule
  \end{tabularx}
\end{table}

\subsection{Codes and Construction}

Each code is defined by a binary $8\times16$ base matrix $B$. The GFlowNet
builds $B$ column by column, choosing for each variable node a degree in
$\{2,3,4\}$ and the check nodes it connects to. The base matrix is then lifted
by a factor of $4$ to a $32\times64$ parity-check matrix $H$ with a
PEG-style lifting procedure guided by the approximate cycle extrinsic message
degree (ACE)~\citep{tian2004selective}, and a code is valid when $H$ has full rank
$32$ over $\mathrm{GF}(2)$, giving an $(n,k)=(64,32)$ code. During training,
the lifting seed varies across updates, so the same base matrix can be lifted
differently when it reappears; for evaluation, the lift is deterministic
given $B$, and the lifted matrix is reused for calibration and testing.
Because each partial base matrix is reached by exactly one sequence of
column choices, every state has a single parent and the backward policy is
$P_B\equiv1$. Construction ends after the last column, so no stop action
competes with the other actions.

\subsection{Channel, Decoding, and Reward}

The nominal channel is Rayleigh fading at $E_b/N_0=5.5$\,dB. Codes are
decoded by normalized min-sum with ten iterations and no early stopping,
scaling each check-to-variable message by $0.65$. During training, the BLER
of each valid code is estimated from $16{,}384$ simulated frames, and its
utility is
\begin{equation*}
  U=-\frac{\log\max\bigl(\mathrm{BLER},\,1/32768\bigr)}{\log 32768}\in[0,1].
\end{equation*}
A valid code receives log-reward $\beta U$, and an invalid code receives a
fixed log-reward of $-50$ at every temperature. Equivalently, $R_\beta(B)=w(B)\,e^{\beta\widetilde U(B)}$, with $w=1$ and
$\widetilde U=U$ for valid codes and $w=e^{-50}$ and $\widetilde U=0$ for
invalid ones, so the target at $\beta=0$ is not uniform over all proposals.
For a fixed reward oracle, the temperature-independent weight $w$ can be
absorbed into the backward path weights, replacing $\nu_s(x)$ by
$w(x)\,\nu_s(x)$ in Proposition~\ref{prop:laplace-representation}, so the
Doob representation and the geometry of
Corollary~\ref{cor:convex-temperature-geometry} still hold, and
$\widetilde U\in[0,1]$ keeps the slope bound. The BLER is re-estimated
whenever a code is evaluated, so the reward is stochastic. Since the TB loss is a squared error in the log-reward, its minimizer
matches the conditional mean $\mathbb E[\log R_\beta]=\beta\,\mathbb
E[\widehat U]$ for valid codes, where the expectation is over the simulated
channel noise and, during training, over the lifting. The target is thus a
tempered reward with utility $\mathbb E[\widehat U]\in[0,1]$, so the Doob
representation and the geometry of
Corollary~\ref{cor:convex-temperature-geometry} still apply to it.
Appendix~\ref{app:qc-controls} tests how sensitive the results are to this
noise. The training range
is $\beta\in[0,\beta_{\mathrm{train}}]$ with
$\beta_{\mathrm{train}}=\log(32768)/0.01\approx1039.7$, at which the target
for valid codes is proportional to $\mathrm{BLER}^{-100}$. Training
temperatures are drawn from a fixed grid of $36$ values spanning this range,
and the Convex Doob GFlowNet uses the multiscale dictionary of
Appendix~\ref{app:basis-dictionaries}.

\subsection{Training and Baselines}

All five temperature-conditioned GFlowNets share one configuration, chosen
in preliminary runs on this task and not tuned further: learning rate $3\times10^{-4}$,
network width $128$, and $5{,}000$ updates with $32$ candidate codes each,
over three training seeds. We evaluate the final checkpoint. PPO and GA use the same number of updates and candidates per update, with
configurations chosen in the same way: PPO with clipping $0.2$ and four
epochs per update, and GA with a population of $32$, $8$ elites, mutation
rate $0.15$, and crossover rate $0.5$. GA keeps an archive of the $4{,}096$
best distinct base matrices found during training, and each of its libraries, the sets of $64$ proposals
from which a code is selected (Appendix~\ref{app:qc-selection}), consists of
$64$ draws with replacement from this archive. For the
PEG reference, every raw base matrix sampled from Convex Doob at
$\beta/\beta_{\mathrm{train}}=1$ provides a degree sequence, with each column
degree repeated four times, from which PEG directly constructs a
$32\times64$ parity-check matrix. Each Convex Doob library thus yields a
library of $64$ PEG codes, selected and tested in the same way.

\subsection{Code Selection and Evaluation}
\label{app:qc-selection}

For each method and seed, we draw four libraries of $64$ proposals each,
without replacing invalid ones. From each library, we select the distinct
valid code with the lowest calibration BLER, estimated from $65{,}536$
frames per code, and evaluate it on $262{,}144$ independent test frames. A
library with no valid code is assigned BLER~$1$. Reported values average the
four libraries within each seed, and bands show one standard deviation over
the three seeds. The selected Convex Doob code reaches a test BLER of
$0.117$ at $\beta/\beta_{\mathrm{train}}=1$ and $0.115$ at $8\times$, against
$0.118$ for PEG, $0.111$ for PPO, and $0.109$ for GA.

\paragraph{Diversity.}
Both diversity measures are computed on the binary base matrices of all $64$
proposals in a library, including invalid ones, and are invariant to
permutations of check and variable nodes. The degree-composition entropy
is the empirical Shannon entropy, in bits, of the variable-degree histograms
$(n_2,n_3,n_4)$ across the $64$ base matrices. The local-connectivity
diversity is the Vendi score~\citep{friedman2023vendi} of the base graphs under a
normalized Weisfeiler--Lehman subtree kernel \citep{shervashidze2011wl} with two refinement rounds,
with check and variable nodes labeled separately; it measures diversity of
local neighborhoods, and its minimum value is~$1$. At $8\times$, Convex Doob
reaches an entropy of $3.97$ bits and a Vendi score of $1.63$, against
$3.55$ and $1.51$ for PPO and $2.87$ and $1.55$ for GA.

\begin{figure}[h]
  \centering
  \includegraphics[width=0.5\textwidth]{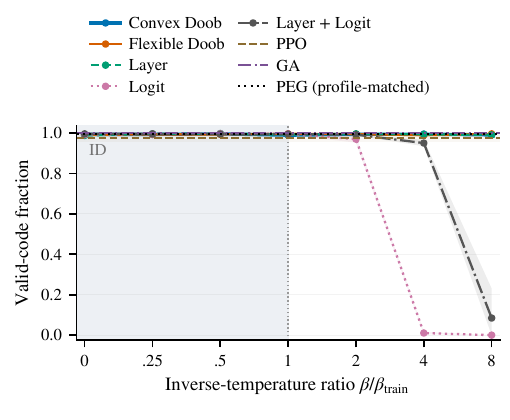}
  \caption{%
    Fraction of valid codes among the proposals of each
    temperature-conditioned GFlowNet on the Rayleigh channel, versus
    $\beta/\beta_{\mathrm{train}}$ (ID shaded). Curves and bands show the mean
    and one standard deviation over three seeds.
  }
  \label{fig:qcldpc-validity}
\end{figure}

\paragraph{Validity.}
The Doob GFlowNets and the Layer GFlowNet produce valid codes at every
temperature, while the valid-code yield of the Logit and Layer + Logit
GFlowNets collapses at low temperatures (Figure~\ref{fig:qcldpc-validity}).
Some of their libraries then contain no valid code at all, which causes the
selection failures in Figure~\ref{fig:qcldpc-rayleigh}(a).

\subsection{Diversity at Matched Quality}
\label{app:qc-diversity}

PPO and GA reach lower error rates than the GFlowNets, so their lower
diversity could simply reflect their higher quality, since better codes may
be more alike. To separate the two, we compare diversity among codes of
matched quality.

\paragraph{Setup.}
For each method and seed, we pool the four libraries of $64$
proposals from Appendix~\ref{app:qc-selection} and keep the valid proposals whose calibration BLER lies in the
common band $[0.115,0.120)$, counting repeated draws. To compare methods on
the same number of codes, we compute the expected degree-composition
entropy of $16$ proposals drawn from this set without replacement, which
the hypergeometric distribution gives exactly, and average the
Weisfeiler--Lehman Vendi score over $256$ such draws. For Convex Doob, we
use the libraries at $1\times$ and $8\times$.

\paragraph{Results.}
The degree-composition entropy is $2.96\pm0.17$ and $2.92\pm0.12$ bits for
Convex Doob at $1\times$ and $8\times$, against $2.79\pm0.40$ for PPO and
$2.61\pm0.14$ for GA (mean $\pm$ one standard deviation over three seeds).
The Weisfeiler--Lehman score shows no consistent difference between the
methods. The entropy comparison holds for the means; in one of the three
seeds, PPO has a higher entropy than Convex Doob. We conjecture that good decoding constrains the local structure of
the graph, whereas different degree compositions can reach similar
quality.

\paragraph{Limitations.}
The band is a compromise. It holds $8.7\%$ and $13.8\%$ of Convex Doob's
proposals at $1\times$ and $8\times$, against $32.4\%$ for PPO and $36.7\%$
for GA, and below a BLER of $0.115$, Convex Doob has too few codes for this
comparison. We chose the band after inspecting how many codes each method
places in it. Within the band, the PPO and GA codes also reach a slightly
lower BLER on independent test simulations, so the band matches quality
closely but not exactly.

\subsection{Channel Mismatch}
\label{app:qc-mismatch}

To test robustness to a channel that differs from the training channel, we
apply position-dependent Rayleigh fading: the first $16$ of the $64$ bit
positions have mean fading power $1-\lambda$, and the remaining $48$ have
$1+\lambda/3$, which preserves the average power. For
$\lambda\in\{0,0.15,0.3,0.45,0.6,0.75,0.9\}$, we reuse each method's libraries from
Appendix~\ref{app:qc-selection} without retraining, reselect the best code by calibration on the mismatched channel,
and test it there with the same frame budgets as above.
Figure~\ref{fig:qcldpc-rayleigh}(d) reports the difference to PPO; its bands
are computed from paired seed differences and therefore include PPO's
variability. At $\lambda=0.9$, codes reselected from Convex Doob libraries at
$1\times$ and $8\times$ have a lower mean BLER than PPO, by $0.37$ and $0.30$
percentage points, while GA is lower than PPO by $2.11$ points and is
better than both Convex settings at every tested $\lambda$.

\subsection{Amortization Across Code Rates}
\label{app:qcldpc-rates}

\begin{figure}[h]
  \centering
  \includegraphics[width=\textwidth]{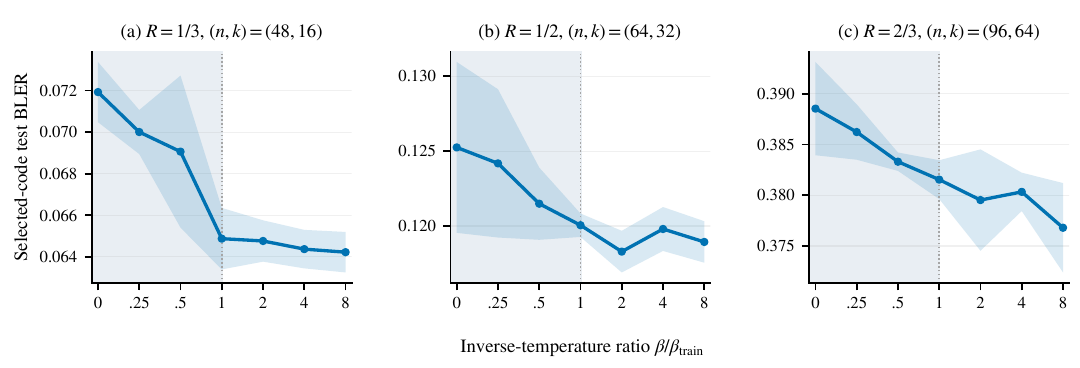}
  \caption{%
    Test BLER of the selected code for a single rate-conditioned Convex Doob
    GFlowNet trained jointly on three code rates, versus
    $\beta/\beta_{\mathrm{train}}$ (ID shaded). Curves and bands show the mean
    and one standard deviation over three seeds; the vertical scales differ.
  }
  \label{fig:qcldpc-crossrate}
\end{figure}

We train a single rate-conditioned Convex Doob policy jointly on three base
matrices with $8$ rows, lifting factor $4$, and $12$, $16$, or $24$ columns,
giving $(n,k)=(48,16)$, $(64,32)$, and $(96,64)$ with rates $1/3$, $1/2$,
and $2/3$. Each of three seeds is trained for $6{,}000$ updates, $2{,}000$ per
rate. Selection follows the protocol above with up to $524{,}288$ calibration
frames per library and $32{,}768$ test frames per selected code. At every
rate, the BLER of the selected code decreases within the training range and
stays at or below its training-boundary level up to $8\times$
(Figure~\ref{fig:qcldpc-crossrate}). Training one shared model takes about
$8.0$ hours on an NVIDIA RTX 5000 Ada GPU, after which generating a library
of $64$ base matrices takes $0.4$ to $0.8$ seconds per rate, before lifting,
calibration, and testing.

\subsection{AWGN Channel}
\label{app:qc-awgn}

\begin{figure}[h]
  \centering
  \includegraphics[width=0.7\textwidth]{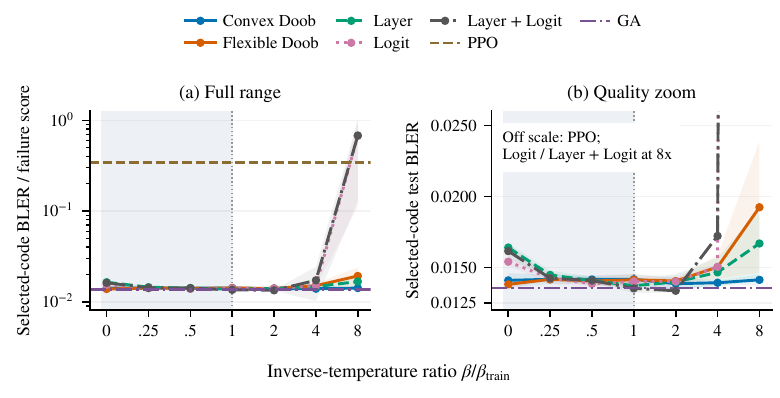}
  \caption{%
    Test BLER of the selected code on the AWGN channel, versus
    $\beta/\beta_{\mathrm{train}}$ (ID shaded): (a) full range on a log scale,
    and (b) a zoom on the valid range. Libraries with no valid code are
    assigned BLER~1. GFlowNet curves and bands show the mean and one standard
    deviation over three seeds; PPO and GA are shown as means.
  }
  \label{fig:qcldpc-awgn}
\end{figure}

On an AWGN channel at $E_b/N_0=4$\,dB, we use the same code, decoder,
training configuration, and selection protocol as on the Rayleigh channel,
with $65{,}536$ calibration frames per code and $1{,}048{,}576$ independent
test frames per selected code (Figure~\ref{fig:qcldpc-awgn}). The selected
Convex Doob code reaches a mean BLER of $0.01417$ at $1\times$ and $0.01413$
at $8\times$, compared with $0.01357$ for GA; on this channel, its quality
stays essentially constant beyond the training range. PPO reaches mean
BLERs of $0.01239$ and $0.01200$ in two of its seeds, the lowest of all
methods, but in its third seed none of the four libraries contains a valid
code. At $8\times$, the Logit and Layer + Logit GFlowNets each produce no
valid code in eight of twelve libraries, namely all four libraries in two of
the three seeds. Every library without a valid code is assigned BLER~$1$.

\subsection{Longer Codes}
\label{app:qc-longer}

Our main experiments use short codes decoded with few iterations, the
regime required by low-latency communication. Here we test whether the
results carry over to longer codes. Unless stated otherwise, the channel,
decoder, reward, and selection protocol are those of the main experiments.

\paragraph{Setup.}
We enlarge either the base matrix, from $8\times16$ to $12\times24$ with a
lifting factor of $8$, which gives a rate-$1/2$ code of length $192$ in
which each column chooses among $12$ check nodes, or the lifting factor,
from $4$ to $16$ with the $8\times16$ base matrices, which gives a
rate-$1/2$ code of length $256$ with an unchanged search space, as in
standardized QC-LDPC codes. For both lengths, we train Convex Doob, PPO,
and GA for $5{,}000$ updates with $32$ candidate codes per update, as in the
main experiments, over three paired seeds, with $16{,}384$ simulated frames
per valid code during training. For each seed, we draw $64$
proposals, estimate the calibration BLER of each distinct valid code from
$262{,}144$ frames, and test the selected code on $1{,}048{,}576$
independent frames.

\paragraph{Results.}
At both lengths, the picture is that of the short codes, with a larger gap
in quality (Table~\ref{tab:qc-longer}). PPO and GA reach a lower BLER, and
Convex Doob generates more diverse codes. Its proposals are nearly all
valid, $767$ of $768$ across both temperatures and lengths. From $1\times$
to $8\times$, the mean BLER of its proposals decreases in all three seeds at
both lengths, from $0.0854$ to $0.0841$ at length $192$ and from $0.0702$
to $0.0695$ at length $256$, while the selected code improves at length
$192$ and stays at the same quality at length $256$. At length $256$, two of
the three PPO runs collapse to a single degree composition, with an entropy
of zero.

\begin{table}[!htbp]
  \centering
  \caption{Longer codes after $5{,}000$ updates: mean calibration BLER of
  the valid proposals, test BLER of the selected code, and
  degree-composition entropy in bits, computed here over the valid
  proposals of each library (mean $\pm$ one standard deviation over three
  seeds).}
  \label{tab:qc-longer}
  \begin{tabular}{llccc}
    \toprule
    Length & Method & Mean proposal BLER & Selected test BLER & Entropy \\
    \midrule
    $192$ & Convex Doob ($1\times$) & $0.0854\pm0.0001$ & $0.0777\pm0.0014$ & $4.46\pm0.21$ \\
          & Convex Doob ($8\times$) & $0.0841\pm0.0013$ & $0.0751\pm0.0020$ & $4.30\pm0.13$ \\
          & PPO                     & $0.0696\pm0.0076$ & $0.0650\pm0.0071$ & $2.18\pm1.76$ \\
          & GA                      & $0.0698\pm0.0007$ & $0.0647\pm0.0004$ & $2.59\pm0.07$ \\
    \midrule
    $256$ & Convex Doob ($1\times$) & $0.0702\pm0.0008$ & $0.0630\pm0.0011$ & $3.92\pm0.26$ \\
          & Convex Doob ($8\times$) & $0.0695\pm0.0007$ & $0.0629\pm0.0006$ & $3.66\pm0.16$ \\
          & PPO                     & $0.0576\pm0.0053$ & $0.0535\pm0.0014$ & $1.18\pm2.05$ \\
          & GA                      & $0.0574\pm0.0006$ & $0.0516\pm0.0017$ & $1.57\pm0.35$ \\
    \bottomrule
  \end{tabular}
\end{table}

\subsection{Lifting and Simulation Noise}
\label{app:qc-controls}

The training reward has two sources of randomness: the lifting, which is
resampled at each evaluation, and the Monte Carlo estimate of the BLER. We
vary both. With stable lifting, each base matrix keeps one fixed lift
throughout training, while the channel noise is still resampled; this also
changes the objective, since a base matrix is then scored by one lift
instead of the average over lifts. We further train with $16{,}384$ or
$65{,}536$ simulated frames per valid code. This gives four configurations,
which we run for Convex Doob and the Layer GFlowNet, the only baseline
GFlowNet that produces a valid code in every library at $8\times$ in the
main experiment, with $5{,}000$ updates and one seed each.
For each configuration, we draw $64$ proposals, select the code with the
lowest calibration BLER from $262{,}144$ frames per distinct valid code,
and test it on $1{,}048{,}576$ independent frames. All configurations use
stable lifting at evaluation.

At $8\times$, the selected Convex Doob code reaches a test BLER between
$0.1135$ and $0.1148$ in all four configurations, against $0.1286$ to
$0.1408$ for Layer (Table~\ref{tab:qc-controls}). In these single-seed
runs, Convex Doob is thus insensitive to both sources of noise and to the
change of objective, and it is better than Layer in all four
configurations. Stable lifting with more frames improves
Layer, but does not remove its loss of quality at low temperatures.

\begin{table}[!htbp]
  \centering
  \caption{Test BLER of the selected code at $8\times$ after $5{,}000$
  updates, under random or stable lifting and $16{,}384$ or $65{,}536$
  simulated frames per valid code during training (one seed each).}
  \label{tab:qc-controls}
  \begin{tabular}{llcc}
    \toprule
    Lifting & Frames & Convex Doob & Layer \\
    \midrule
    Random & $16{,}384$ & $0.1135$ & $0.1368$ \\
    Random & $65{,}536$ & $0.1147$ & $0.1408$ \\
    Stable & $16{,}384$ & $0.1148$ & $0.1355$ \\
    Stable & $65{,}536$ & $0.1147$ & $0.1286$ \\
    \bottomrule
  \end{tabular}
\end{table}

\subsection{Computational Cost}
\label{app:qc-cost}

\paragraph{What is matched.}
Every method receives $5{,}000\times32=160{,}000$ candidate codes during
training or search, and each valid candidate is simulated with $16{,}384$
frames. The GFlowNets additionally use $32$ proposals to initialize
$\log Z$. GA evaluates all $32$ members of each generation, including the
retained elites, and its archive stores codes that were already evaluated,
so it adds no simulations. Invalid candidates count toward the budget but
skip the BLER simulation, so the realized simulation work depends slightly
on how many valid codes a method proposes.

\paragraph{What is not matched.}
The methods also differ in work outside the reward: the Doob GFlowNets
evaluate a potential at every successor state, and the methods draw
different numbers of proposals to track progress during training, which do
not affect training itself: $22{,}848$ for each GFlowNet, $3{,}264$ for PPO,
and $1{,}632$ for GA. The budgets are therefore matched
in candidates and simulated frames per valid code, not in wall-clock time.
Table~\ref{tab:qc-cost} reports the realized simulation work and the
recorded runtimes, which include monitoring and are measured slightly
differently across methods, so they are approximate. On HyperGrid, where we
can match training time directly, Convex Doob keeps the lowest OOD error
despite completing fewer updates (Appendix~\ref{app:compute-matched}).

\begin{table}[!htbp]
  \centering
  \caption{Realized training simulation, excluding initialization and
  monitoring, and recorded runtime, including monitoring, for the main
  Rayleigh experiment (means over three seeds; runtimes with one standard
  deviation).}
  \label{tab:qc-cost}
  \begin{tabular}{lcc}
    \toprule
    Method & Simulated frames ($10^9$) & Runtime (h) \\
    \midrule
    Convex Doob   & $2.609$ & $5.85\pm0.22$ \\
    Flexible Doob & $2.609$ & $5.83\pm0.24$ \\
    Layer         & $2.608$ & $4.94\pm0.02$ \\
    Logit         & $2.609$ & $4.56\pm0.00$ \\
    Layer + Logit & $2.608$ & $5.05\pm0.01$ \\
    PPO           & $2.557$ & $4.96\pm0.05$ \\
    GA            & $2.569$ & $3.22\pm0.02$ \\
    \bottomrule
  \end{tabular}
\end{table}

\paragraph{After training.}
A trained GFlowNet covers all temperatures, and in
Appendix~\ref{app:qcldpc-rates} several code rates, without retraining:
generating a library of $64$ base matrices takes $0.4$ to $0.8$ seconds per
rate, before lifting, calibration, and testing. PPO and GA, as configured
here, return one result per run.

\clearpage

\section{What If Doob GFlowNets Use a Temperature-Conditioned Backward Policy?}
\label{app:conditioned-pb}

Our theory takes the backward policy to be shared across temperatures, and
all Doob GFlowNets in the main text follow this choice, whereas the
baselines may select a backward policy conditioned on $\beta$
(Appendix~\ref{app:selection-training}). This appendix asks what the Doob
GFlowNets gain and lose when they are given the same freedom.

\paragraph{Training.}
The conditioned variant leaves the forward policy unchanged: its logits are
$b_\phi(s,a)+G_\theta(s_a,\beta)$, with the same Convex or Flexible Doob
potentials as in the main text. Only the backward policy changes, from
$P_{B,\psi}(s\mid s')$ to $P_{B,\psi}(s\mid s',\beta)$, which appends
$\beta/12$ to its child embedding (Appendix~\ref{app:architectures}) and is
initialized to the uniform policy. Both policies are
trained jointly with the TB loss~\eqref{eq:conditional-tb}, with the forward
and backward probabilities evaluated at the same sampled $\beta$. The
learning rate, maps, seeds, temperature sampling, and training budget are
the same as for the version with a shared backward policy.

\paragraph{What changes in theory.}
With a shared $P_B$, the flow at every temperature is determined by the
tempered rewards and this one $P_B$, so each temperature has a single exact
forward policy, and its dependence on $\beta$ is the Doob transform of
Proposition~\ref{prop:doob-representation}, with the geometry of
Corollary~\ref{cor:convex-temperature-geometry}. A conditioned $P_B$ removes
this link. At each temperature, training may now settle on any forward
policy whose terminal distribution matches the target, each paired with its
own backward policy. The shared solution is still one of them, so no exact
solution is lost, but the solution that training finds need no longer come
from a single $P_B$. Its potentials then need not match the canonical ones
up to the shifts of Proposition~\ref{prop:identifiability}, and the
convexity and slope bounds of Convex Doob are no longer guaranteed to
describe the exact response. The architecture still imposes them, now as an
inductive bias without a guarantee behind it.

\paragraph{Results.}
Table~\ref{tab:conditioned-pb} compares the two versions. In the narrow
training ranges, they give nearly the same OOD error, with differences of at
most $0.005$. In the wide training range, the conditioned version reduces
the TV of Convex Doob at $\beta=2000$ from $0.204$ to $0.109$. Convex Doob
stays well ahead of the baselines in both cases.

\paragraph{An open question.}
Why conditioning helps over the wide range remains open. We conjecture that
the extra freedom eases optimization. On $[0,1000]$, the targets range from
uniform to nearly concentrated on the peaks, and a shared $P_B$ must route
the flow for all of them at once; a conditioned $P_B$ lets each temperature
use its own routing, and part of the temperature dependence moves into the
backward network, as we also observe for the Logit GFlowNet
(Appendix~\ref{app:hypergrid-8d}). How to exploit this freedom while keeping
the guarantees of a shared $P_B$ is a question for future work.

\begin{table}[h]
  \centering
  \caption{Exact terminal TV at the indicated OOD temperature for Doob
  GFlowNets whose learned backward policy is conditioned on $\beta$ or
  independent of it, averaged over the four confirmation maps of each family
  with five seeds per map.}
  \label{tab:conditioned-pb}
  \begin{tabular}{llccc}
    \toprule
    Setting & Method & $\beta$ & Conditioned & Independent \\
    \midrule
    Four peaks, $[0,6]$      & Convex Doob   & 96   & 0.937 & 0.939 \\
    Four peaks, $[0,12]$     & Convex Doob   & 96   & 0.230 & 0.228 \\
    Four peaks, $[0,24]$     & Convex Doob   & 96   & 0.076 & 0.074 \\
    Sixteen peaks, $[0,12]$  & Flexible Doob & 96   & 0.835 & 0.830 \\
    Four peaks, $[0,1000]$   & Convex Doob   & 2000 & 0.109 & 0.204 \\
    \bottomrule
  \end{tabular}
\end{table}

\end{document}